\documentclass[10pt,twocolumn,letterpaper]{article}

\usepackage[pagenumbers]{cvpr} 

\usepackage{colortbl}
\usepackage{multirow}
\usepackage{cuted}
\usepackage[labelstoglobalaux]{bibunits}
\usepackage{etoolbox}
\makeatletter
\patchcmd{\@startbibunit}{\endlinechar-1}
    {\endlinechar-1\catcode`\@=11\relax}{}
    {\PackageError{supplementary-bibliography}{Cannot patch bibunits auxiliary reader}{}}
\makeatother

\DeclareRobustCommand{\ours}{\textsc{DreamOne}\xspace}

\usepackage{times}
\usepackage{latexsym}

\usepackage[T1]{fontenc}

\usepackage[utf8]{inputenc}

\usepackage{microtype}

\usepackage{inconsolata}

\usepackage{graphicx}
\usepackage{placeins}
\usepackage[normalem]{ulem}

\usepackage{amsthm}
\theoremstyle{plain}

\theoremstyle{definition}

\theoremstyle{remark}

\usepackage[most]{tcolorbox}
\usepackage{multicol}

 \makeatletter
\def\@fnsymbol#1{\ensuremath{\ifcase#1\or \dagger\or \ddagger\or
  \mathsection\or \mathparagraph\or \|\or **\or \dagger\dagger
  \or \ddagger\ddagger \else\@ctrerr\fi}}
\makeatother

\usepackage{dsfont}

\usepackage{multirow}
\usepackage{amsthm,amssymb,lipsum}
\usepackage{mathrsfs}
\usepackage{mathtools}
\usepackage{enumerate}
\usepackage{colortbl}
\usepackage{wrapfig}
\usepackage{bbding}
\usepackage{pifont}
\usepackage{xspace}
\usepackage{amsmath}
\usepackage{wasysym}
\usepackage{textcomp}
\usepackage[bottom]{footmisc}

\usepackage{makecell}

\usepackage{color}
\usepackage{tocloft}
\usepackage{caption}
\usepackage{float}
\usepackage{amsmath}
\usepackage{listings}
\lstdefinestyle{mypython}{
  language=Python,
  basicstyle=\ttfamily\small,
  numbersep=8pt,
  tabsize=4,
  showstringspaces=false,
  keywordstyle=\color{blue},
  stringstyle=\color{teal!70!black},
  commentstyle=\color{gray},
  breaklines=true
}
\usepackage{afterpage}

\usepackage{stackengine}

\usepackage[commandnameprefix=always]{changes}

\usepackage{bbm}

\usepackage{duckuments}

\usepackage{tabularx}
\usepackage{booktabs}
\usepackage[percent]{overpic}
\usepackage{adjustbox}
\usepackage{utfsym}
\usepackage{thmtools,thm-restate}

\usepackage{epigraph}
\usepackage{soul}

\definecolor{drp-blue}{HTML}{1f77b4}
\definecolor{pretty-blue}{RGB}{0, 113, 188}
\definecolor{kaiming-green}{RGB}{57,181,74} 
\definecolor{mypurple}{RGB}{55,0,168} 
\definecolor{icmlblue}{rgb}{0,0.08,0.45} 
\definecolor{linecolor1}{HTML}{F1F7FB}
\definecolor{linecolor2}{HTML}{E3EFF7}
\definecolor{linecolor3}{HTML}{D5E4F0}

\definecolor{reconcolor}{HTML}{412F8A}
\definecolor{runpei-orange}{HTML}{F35F27}
\definecolor{runpei_blue}{HTML}{14294B}
\definecolor{datacolor}{HTML}{0009BF}
\definecolor{vitcolor}{HTML}{fc8e62}
\definecolor{xycolor}{HTML}{EF98AA}
\definecolor{lightpink}{HTML}{F9F0EE}
\definecolor{deeppink}{HTML}{EBD9E4}
\definecolor{lightpurple}{RGB}{123,107,143}
\definecolor{lightyellow}{RGB}{200,180,120}
\definecolor{MorandiLightBlue}{RGB}{180,200,240}
\definecolor{MorandiLighterBlue}{RGB}{240,245,255}
\definecolor{MorandiPink}{RGB}{200, 160, 180}
\definecolor{MorandiLightPink}{RGB}{250, 240, 245}

\definecolor{MorandiLightPink}{RGB}{250, 240, 245}
\definecolor{MorandiLightPink}{RGB}{250, 240, 245}

\usepackage{enumitem}

\definecolor{cvprblue}{rgb}{0.21,0.49,0.74}
\usepackage[pagebackref,breaklinks,colorlinks,allcolors=cvprblue]{hyperref}

\def\confName{CVPR}
\def\confYear{2027}

\title{{\scshape DreamOne:}
Video-Only Dreaming Enables Self-Improving\\ Unified World-Action Models}

\author{%
Junyu Zhang\textsuperscript{1}\thanks{Equal contribution.\newline
  \hspace*{1.8em}Correspondence to:\hspace{1pt}%
  \texttt{\{junyuz6,\hspace{0.8pt}jiayuanm\}@engineering.upenn.edu}}\hspace{.85em}%
Mingtong Zhang\textsuperscript{2*}\hspace{.85em}%
Runpei Dong\textsuperscript{3,4*}\hspace{.85em}%
Xialin He\textsuperscript{3,4}\hspace{.85em}%
Edison Zhu\textsuperscript{2}\hspace{.85em}%
Yuchen Zhou\textsuperscript{1}\\[1pt]
Saurabh Gupta\textsuperscript{4}\quad
C. Karen Liu\textsuperscript{3,5}\quad
Dhruv Shah\textsuperscript{2}\quad
Huan Zhang\textsuperscript{4}\quad
Jiayuan Mao\textsuperscript{1,3}\\[4pt]
{\normalsize \textsuperscript{1}University of Pennsylvania\quad
\textsuperscript{2}Princeton University\quad
\textsuperscript{3}Amazon FAR}\\
{\normalsize \textsuperscript{4}University of Illinois Urbana-Champaign\quad
\textsuperscript{5}Stanford University}\\[2pt]
{\fontsize{11}{13}\fontfamily{pcr}\selectfont
 \href{https://projects.thelabone.org/dreamone/}{\textcolor[HTML]{CC277D}{https://projects.thelabone.org/dreamone/}}}
}

\makeatletter
\let\dreamoneoriginalmaketitle\@maketitle
\patchcmd{\dreamoneoriginalmaketitle}{\vskip .375in}{\vspace*{-6.6mm}}%
  {}{\PackageWarning{dreamone}{Could not adjust title spacing}}
\def\@maketitle{%
  \dreamoneoriginalmaketitle
  \vspace*{-24pt}%
  \vspace{-1em}
  \begin{center}
    \includegraphics[width=1.0\textwidth]{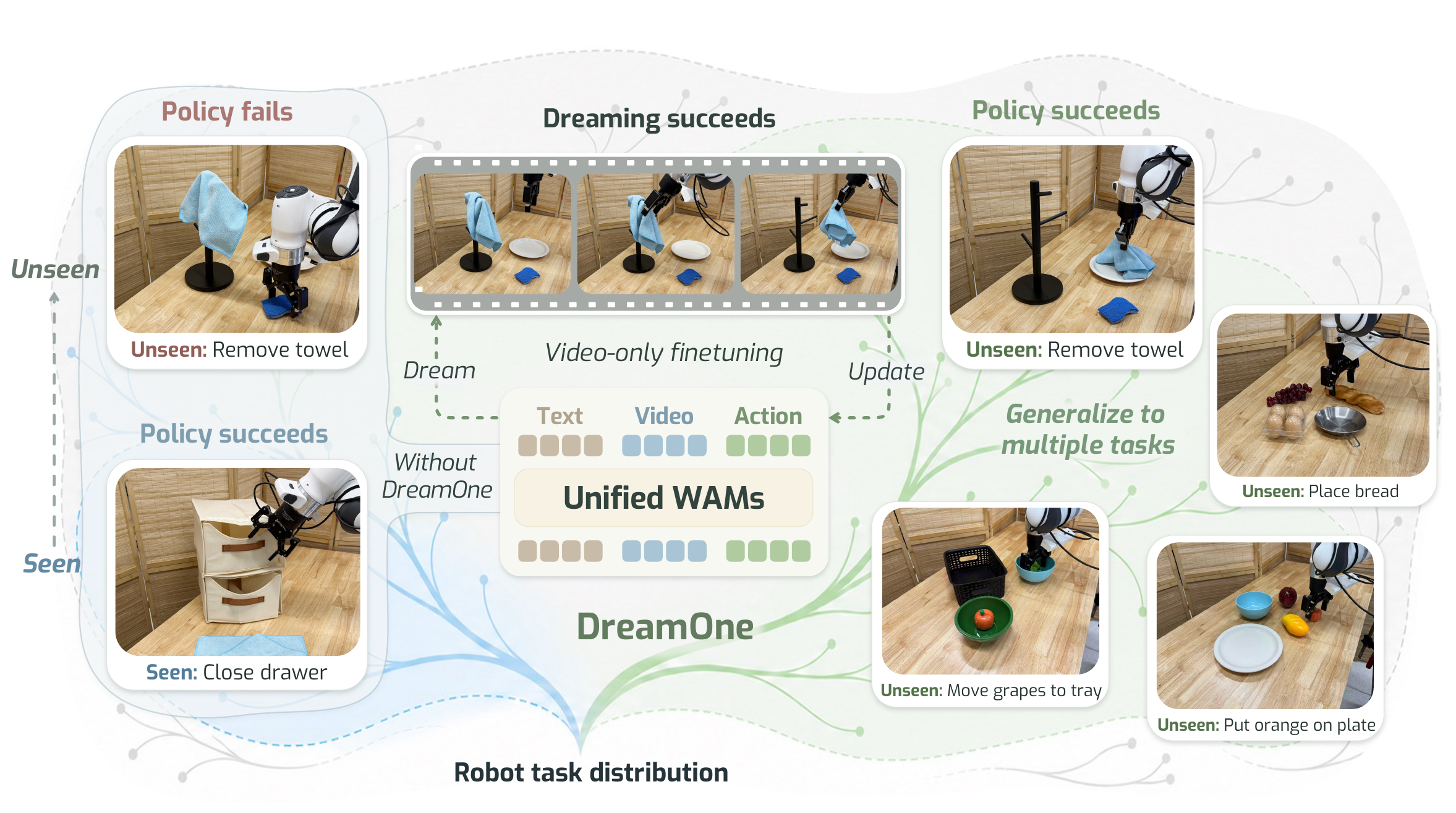}
    \captionsetup{skip=3pt}
    \captionof{figure}{\textbf{\ours expands robotic task coverage through video-only dreaming and finetuning.}
    \ours generates and selects successful video predictions for unseen tasks even when the base policy fails. It then performs video-only finetuning of the model at test time, enabling the updated policy to succeed on previously failed tasks and generalize to additional unseen tasks.}
    \label{fig:teaser}
  \end{center}
  \vspace*{4pt}%
}
\makeatother

\begin{document}
\raggedbottom
\maketitle
\begin{abstract}
We aim to unlock the full potential of world-action models (WAMs) in transferring their rich video knowledge of physical interactions and language grounding to robotic actions, particularly for generalization to unseen tasks.
Our approach builds on two insights: (1) adapting WAMs to imagine successful video futures can also improve their action predictions, and (2) the correctness of imagined videos is easier to assess than that of actions, as it can be directly evaluated through multimodal understanding without physical execution.
Building on these insights, we present \ours, a test-time self-improvement framework that leverages the video generation and understanding capabilities of unified WAMs for self-rewarded video dreaming.
Specifically, \ours generates imagined future trajectories for unseen tasks and uses video understanding to evaluate and select successful rollouts.
These selected videos are then incorporated into test-time finetuning, without requiring additional action demonstrations or physical interactions.
Extensive experiments in simulation and real-world Franka manipulation demonstrate that \ours substantially improves generalization to unseen tasks while preserving existing capabilities, with further gains from iterative self-improvement.
We further show that video-only training exhibits favorable scaling behavior and enables efficient adaptation without action labels, suggesting a promising direction for training general multimodal models beyond WAMs.
\end{abstract}
\vspace{-1em}
\section{Introduction} \label{sec:intro}

\noindent World-action models (WAMs)~\cite{DreamZero,Lingbot-VA,Cosmos-policy,DreamVLA} represent an emerging paradigm in robot learning that leverages Internet-scale video knowledge. Through large-scale video pretraining~\cite{Wan,Cosmos-Video}, video models acquire rich spatiotemporal priors that capture physical dynamics and language grounding. Building on these foundations, WAMs leverage such vision-language knowledge to guide robotic action prediction and facilitate generalization.
However, effectively transferring this knowledge to action prediction remains challenging. Despite their promising capabilities, existing WAMs still struggle to generalize to unseen tasks, particularly those involving novel object-goal compositions and unfamiliar environments~\cite{VPP2,TR,EVO-WAM}. Additional real-world demonstrations or interactions could help improve policy performance, but collecting such data at test time is often difficult to scale or even infeasible~\cite{Vlaw,Ctrl-world,Rise,RoboTTT}. In this work, we focus on improving WAM generalization at test time {\em without requiring additional real-world interactions.}

The limited generalization of WAMs arises from two failure modes: (1) the video model fails to imagine a successful future trajectory for an unseen task, or (2) the action prediction model fails to translate a correctly imagined future into executable actions. The first failure mode deserves particular attention, as even accurate action translation cannot compensate for unsuccessful future imagination.
Interestingly, we find that, in recent WAMs, when the video prediction module has been trained to predict correct future frames in unseen tasks, the corresponding predicted actions are often successful as well. This observation suggests that improving the quality of imagined futures alone could be an effective way to improve action generalization.

Furthermore, from the test-time scaling perspective, while evaluating the correctness of predicted actions typically requires physical execution or accurate action-conditioned simulation, the success of an imagined video rollout can be assessed directly by multimodal understanding models. Recent unified WAMs~\cite{Cosmos-3,UniWAM,Motus}, which integrate video generation, video understanding, and action prediction within a single architecture, make this particularly appealing.

Motivated by these, we present \ours (Figure~\ref{fig:teaser}), a test-time self-improvement framework that enables unified WAMs to improve generalization to unseen tasks through self-rewarded video dreaming. The key insight is that WAMs can improve their action generalization by learning from successful imagined futures, without requiring additional action supervision. Specifically, \ours leverages {\em test-time dream scaling}: the unified WAMs imagine diverse future trajectories for unseen tasks (with the video generation capability), and identify successful ones (with the video understanding capability). The selected videos are then used for test-time finetuning of the model, improving the model's ability to make successful video prediction and, subsequently, correct action predictions. In this way, \ours enables \textit{video-only} self-improvement of WAMs without additional action supervision at test time.

Our empirical studies in LIBERO simulation~\cite{LIBERO} and real-world
Franka manipulation reveal three key insights:

\begin{itemize}
    \item \textit{Self-improvement is possible}: We identify the quality of imagined futures as a key factor limiting WAM generalization. Building on this insight, unified WAMs can improve themselves through video-only dreaming, even without new interactions.
It also extends to standard WAMs paired with external multimodal understanding models.
    \item \textit{Self-improvement is efficient}: 
A small amount of test-time rollout and training is sufficient to unlock capabilities already latent in pretrained WAMs, rather than requiring extensive retraining on new demonstrations.
    \item \textit{Video-only training has broader potential.}
We identified favorable scaling behaviors and one-shot adaptation, showing that scaling video supervision on unseen tasks can effectively improve action learning without any action data. These findings suggest a promising training paradigm for general multimodal models beyond WAMs.
\end{itemize}

\begin{figure*}[!t]
    \centering
    \includegraphics[width=\textwidth]{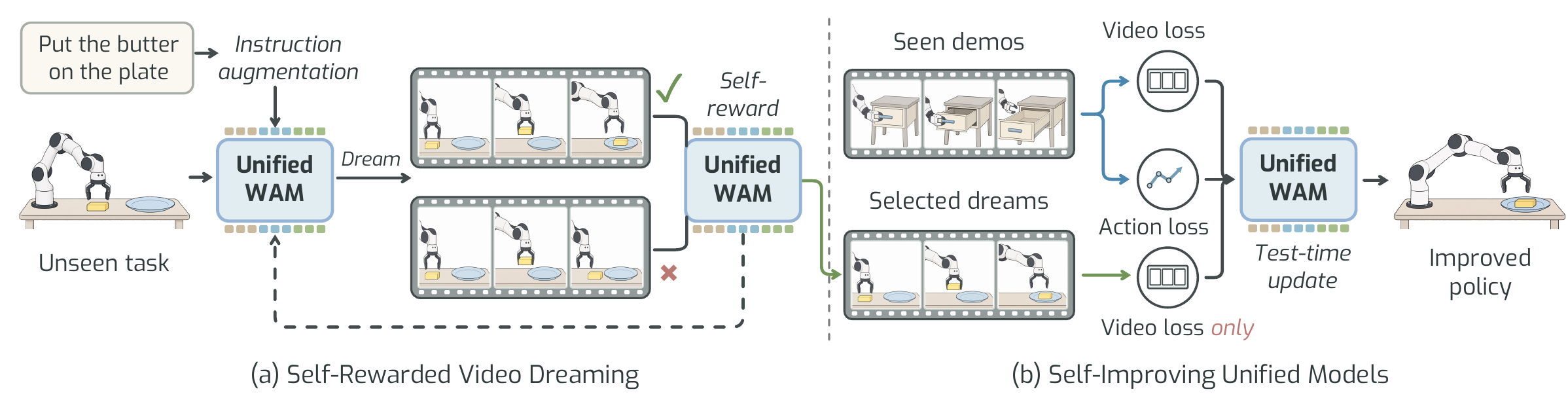}
    \captionsetup{skip=3pt}
    \caption{\textbf{Overview of \ours.}
    (a) \textbf{Self-rewarded video dreaming.} Given an unseen task, \ours augments task instructions to generate candidate videos and selects successful ones through self-rewarding.
    (b) \textbf{Self-improving unified models.} \ours finetunes the unified model using video-only supervision on selected dreams. This test-time tuning substantially increases the unseen task generalization.}
    \label{fig:framework}
    \vspace{-4pt}
\end{figure*}

\begingroup
\setlength{\abovedisplayskip}{5pt plus 1pt minus 1pt}
\setlength{\belowdisplayskip}{5pt plus 1pt minus 1pt}
\setlength{\abovedisplayshortskip}{3pt plus 1pt minus 1pt}
\setlength{\belowdisplayshortskip}{5pt plus 1pt minus 1pt}
\section{\ours}
\label{sec:methodology}
\noindent We introduce \ours, a test-time self-improvement framework that leverages
self-generated videos to improve the generalization of unified WAMs.
Specifically, we present how unified models generate and evaluate videos for unseen tasks, and utilize them for efficient policy improvement.

\subsection{Problem Formulation}
\label{sec:problem-formulation}

\noindent\textbf{Unified World-Action Models.}
We consider a unified world-action model $M_\theta$ that integrates three capabilities. Given an observation history $o_{\leq t}$ and a language instruction $\ell$, the model provides a unified interface for (1) generating future video trajectories $v_{t+1:t+T}$, (2) understanding and evaluating any video trajectories, and (3) predicting robot action sequences $a_{t:t+H-1}$, where $T$ and $H$ denote the video and action prediction horizons. Our framework is agnostic to particular modeling choices and only assumes that the model supports the three capabilities described above.

\medskip
\noindent\textbf{Test-Time Self-Improvement.}
Improving generalization of the model to arbitrary unseen tasks is challenging. We therefore consider a {\it test-time improvement} setting in which a WAM, pretrained on a set of source tasks $\mathcal{T}_{\textit{src}}$, is adapted to a new set of target tasks $\mathcal{T}_{\textit{tgt}}$. The training data for the source tasks is  $\mathcal{D}_0=\{(V_i,A_i,\ell_i)\}_{i=1}^{N}$, where $V_i$ denotes
the demonstration video, $A_i$ the corresponding action trajectory, and $\ell_i$ the language instruction.
For each target task, the model is provided with an initial observation $o_0$ and a language instruction $\ell$, but no expert demonstrations, ground-truth actions, or physical interaction experience.

Our goal is to adapt the pretrained model $M_\theta$ on $\mathcal{D}_0$ into $M_{\theta'}$ to maximize its overall task success rate on $\mathcal{T}_{\textit{tgt}}$, while preserving its performance on $\mathcal{T}_{\textit{src}}$.

\subsection{Self-Rewarded Video Dreaming}
\label{sec:self-rewarded-video-dreaming}

The design of \ours builds on two key insights: (1) improving the quality of imagined future videos can also improve action prediction; and (2) the success of imagined videos can be more easily assessed through multimodal understanding than that of predicted actions. Motivated by these insights, we first leverage the video generation and understanding capability of unified WAMs to produce successful video demonstrations for unseen tasks. As illustrated in Fig.~\ref{fig:framework}a, this process consists of three steps: (1) \textit{instruction augmentation}, which enriches task instructions with detailed descriptions to guide video generation; (2) \textit{video dreaming}, which generates candidate future videos for unseen tasks; and (3) \textit{self-rewarding}, which leverages the model's video understanding capability to evaluate and select successful imagined videos. The selected videos then serve as supervision for self-improvement.

\medskip
\noindent\textbf{Detailed Instruction Augmentation.}
Motivated by VPP2~\cite{VPP2}, to provide more informative conditions for better video generation, we prompt the unified model to
expand the original language instructions into detailed descriptions of the
intended manipulation process. Given an initial observation $o_0$ and a language instruction $\ell$,
we sample $K$ detailed descriptions,
$
    \ell'_k \sim p_\theta(\cdot\mid o_0,\ell), \quad k=1,\ldots,K.
$
For seen tasks,
these descriptions are paired with expert demonstration videos to finetune the unified WAM, whereas for unseen tasks, they provide language
conditions for generating candidate future videos.

\medskip
\noindent\textbf{Video Dreaming.}
At test time, for each unseen task, we sample multiple candidate
videos using different random seeds, conditioned on its initial observation $o_0$ and different augmented
language descriptions $\ell'_k$:
\begin{equation}
    \hat{V}\sim p_{\theta_v'}(\cdot\mid o_0,\ell'_k),
    \label{eq:candidate-video-sampling}
\end{equation}
$\theta_v'$ denotes the video generator parameters, which can be different from $\theta$. In practice, to enhance the video model's generalization capabilities, we will finetune a pretrained video generator (e.g., Cosmos~\cite{Cosmos-3}) through low-rank adaptation (LoRA)~\cite{Lora}, using only videos from $\mathcal{D}_0$. For weak video models, adopting full finetuning may compromise generalization, as also documented in \cite{TR}.

\medskip
\noindent\textbf{Self-Rewarded Video Filtering.}
After generating diverse candidate videos, we select generations that faithfully follow the intended task. In particular, we evaluate each generated
video $\hat{V}$ against its original language instruction $\ell$.
The model assesses task completion and manipulation consistency to produce
a binary self-reward $r$:
\begin{equation}
    r = R_\theta(\hat{V},\ell)\in\{0,1\},
    \label{eq:binary-self-reward}
\end{equation}
where $R_\theta$ denotes the model-based evaluation function, and $r=1$ only
when all criteria are satisfied.
Based on this reward, we construct a filtered video dataset:
\begin{equation}
    \mathcal{D}_1^v =
    \left\{(\hat{V},\ell)\mid R_\theta(\hat{V},\ell)=1\right\}.
    \label{eq:filtered-video-dataset}
\end{equation}

\noindent\textbf{Remark: Test-Time Scaling.}
Our approach can be viewed as a form of test-time scaling that leverages diversity in both language generation and video generation to explore a broad space of imagined videos. This is, in spirit, similar to leveraging synergies between understanding and generation in unified multimodal models~\cite{HermesFlow,GvU}. Here, we employ the same unified WAM as both a generator and a critic. Unlike prior approaches that primarily improve visual generation, our framework further translates these self-evaluated visual experiences into improved robotic actions.

\subsection{Self-Improving Test-Time Finetuning}
\label{sec:self-improving-unified-models}

Next, we leverage $\mathcal{D}_1^v$ to refine the video prediction behavior of $M_\theta$ while retaining its performance on source tasks. We achieve this through a lightweight test-time finetuning, 
\begin{equation}
    \mathcal{L} =
    \mathcal{L}_a(\mathcal{D}_0) + \lambda\left(\mathcal{L}_v(\mathcal{D}_0) + \mathcal{L}_v(\mathcal{D}_1^v)\right),
    \label{eq:policy-adaptation-objective}
\end{equation}
where $\mathcal{L}_a$ and $\mathcal{L}_v$ are action prediction and video
generation losses. $\lambda$ balances these two objectives.
We retain each model's original video and action training objectives,
typically flow matching~\cite{FlowMatching} or diffusion denoising~\cite{DiffusionPolicy}.
As illustrated in Figure~\ref{fig:framework}b, the video loss is computed on both $\mathcal{D}_0$ and $\mathcal{D}_1^v$, while the action loss is computed only on $\mathcal{D}_0$.

Overall, our approach offers a data-efficient and scalable framework for
test-time self-improvement. By leveraging its own visual understanding to
refine video generation, the unified model can progressively improve its
capabilities.

\medskip
\noindent\textbf{Iterative Video Self-Distillation.}
The self-rewarded video dreaming and finetuning process can be extended to iterative
self-improvement. At each iteration $j$, we finetune the video generator on $\mathcal{D}_0 \cup \mathcal{D}_{j-1}^v$ to obtain updated
parameters $\theta_v^{(j)}$, starting from $\theta_v^{(0)}=\theta_v'$.
The updated generator is then used to produce candidate videos for the next iteration,
$\hat{V}_{j} \sim p_{\theta_v^{(j)}}(\cdot\mid o_0,\ell'_k)$, where $k=1,\ldots,K$.
The generated videos are evaluated using the same self-rewarding criteria
to construct $\mathcal{D}_{j}^v$, followed by the test-time finetuning process.

The detailed self-rewarding criteria and self-improvement procedures are provided in Appendix~\textcolor{cvprblue}{\ref*{sec:appendix-method-details}}.
\endgroup

\section{Elicit Generalization of Unified WAMs with Video Dreaming}
\label{sec:experiments}

In this section, we systematically investigate the effectiveness and generality of video-only self-improvement. Our experiments reveal two key findings. First, WAMs can substantially improve their generalization to unseen tasks by learning from self-generated videos, without additional action data. Second, such self-improvement is both data- and training-efficient. In the following Section~\ref{sec:analyses}, we further investigate the scaling behaviors of video and action supervision, revealing insights into their interplay and suggesting that the benefits of video-only learning may extend beyond WAMs to broader multimodal learning paradigms.

\subsection{Experimental Setup}
\label{sec:experimental-setup}

\medskip
\noindent\textbf{Base Models and Baselines.} We adopt Cosmos3-Nano~\cite{Cosmos-3} as the base model, which is a native unified model with joint video-action generation.
For simulation experiments, we include representative baselines from three
model families: VLAs ($\pi_0$~\cite{pi_0}, $\pi_{0.5}$~\cite{pi_0.5}, and MolmoAct~\cite{Molmoact}),
WAMs (DreamVLA~\cite{DreamVLA}, Fast-WAM~\cite{Fast-wam}, Mimic-Video~\cite{Mimic-video},
DiT4DiT~\cite{Dit4dit}, Cosmos-Policy~\cite{Cosmos-policy}, and
OpenWAM-$\alpha$~\cite{Openwam}), and unified models
(Cosmos3-Nano~\cite{Cosmos-3}). Beyond comparisons across model families, we also evaluate
Temporal Ratio~\cite{TR}\footnote{Temporal Ratio was originally evaluated on its own model architecture. For a fair comparison, we adapt its test-time guidance strategy to Cosmos3-Nano, ensuring both methods are evaluated on the same base model.}, an alternative test-time
method, using the same Cosmos3-Nano base model.
Furthermore, to demonstrate the extension capability of \ours on non-unified WAMs, we build a simulation baseline on an IDM-based WAM VPP2~\cite{VPP2}.
We pair VPP2 with Qwen3-VL-235B-A22B~\cite{bai2025qwen3} for instruction augmentation and video filtering. We denote this unified system as VPP2$^{*}$.
For real-world
evaluation, we compare against $\pi_{0.5}$~\cite{pi_0.5},
DreamZero~\cite{DreamZero}, and Cosmos3-Nano~\cite{Cosmos-3}, covering all
three model families.

\medskip
\noindent\textbf{Implementations.}
We initialize self-improvement from the respective baselines trained on the
original demonstrations. For video dreaming, the Cosmos3-Nano video generator
is independently finetuned on expert videos using LoRA, while VPP2$^{*}$ directly
reuses the video model from its trained baseline. We sample $K=2$ detailed
descriptions per instruction and generate $50$ candidate videos for each unseen
task using different random seeds. 

\medskip

\begin{table*}[t]
    \centering
    \captionsetup{skip=6pt}
    \definecolor{liberoimprovement}{HTML}{B84412}
    \caption{\textbf{LIBERO success rates (\%) on in-distribution (ID) and
    out-of-distribution (OOD) suites.}
    We compare VLA and WAM baselines with
    VPP2$^{*}$ and Cosmos3-Nano before and after applying \ours.
    $^{*}$VPP2 is paired with Qwen3-VL-235B to form a unified system.
    Numbers in \textcolor{liberoimprovement}{orange} indicate improvements relative
    to the base model.
    Dashes mark unavailable results; Mimic-Video's Avg.~ID covers three suites.
    Bold numbers indicate the best performance within each category,
    with VPP2$^{*}$ and Cosmos3-Nano variants compared separately.
    }
    \label{tab:libero-main-results}
    \begingroup
    \fontsize{9.5}{11.4}\selectfont
    \setlength{\tabcolsep}{1.60mm}
    \renewcommand{\arraystretch}{1.03}

    \definecolor{liberoavg}{HTML}{EDF1F4}
    \definecolor{liberodreamone}{HTML}{FCE8E6}
    \definecolor{liberointersection}{HTML}{F1D0CD}

    \newcommand{\best}[1]{\textbf{#1}}
    \newcommand{\avgscore}[1]{#1}
    \newcommand{\oodscore}[2][]{#2\rlap{#1}}
    \newcommand{\avgdelta}[3][liberoimprovement]{%
        \oodscore[\ensuremath{_{\text{\textcolor{#1}{#3}}}}]{#2}%
    }

    \newlength{\liberocategorywidth}
    \setlength{\liberocategorywidth}{26.5mm}

    \newlength{\liberomethodwidth}
    \settowidth{\liberomethodwidth}{+ Video-Only Self-Improve Iter.~1}
    \addtolength{\liberomethodwidth}{-7mm}

    \newcommand{\liberoiteration}[1]{%
        \makebox[\liberomethodwidth][l]{+ \ours Iteration~#1}%
    }

    \newcommand{\liberotabular}{%
    \begin{tabular}{@{}
        >{\centering\arraybackslash}p{\liberocategorywidth}
        l<{\hspace{3.5mm}}
        *{4}{c}
        >{\columncolor{liberoavg}}c
        *{3}{c}
        >{\columncolor{liberoavg}}c
        @{\hspace{0.5em}}}
        \toprule
        \multicolumn{1}{c}{\multirow{2}{*}{\textbf{Category}}}
        & \multicolumn{1}{c}{\multirow{2}{*}{\textbf{Method}}}
        & \multicolumn{5}{c}{\textbf{In-Distribution}}
        & \multicolumn{4}{c}{\textbf{Out-of-Distribution}} \\
        \cmidrule(lr){3-7} \cmidrule(lr){8-11}
        & & \textbf{Spatial} & \textbf{Object} & \textbf{Goal}
        & \textbf{Long} & \makebox[3em][c]{\textbf{Avg. ID}}
        & \textbf{Spatial} & \textbf{Object} & \textbf{Goal}
        & \textbf{Avg. OOD} \\
        \midrule

        \multirow{3}{*}{\textit{VLAs}}
        & $\pi_0$~\cite{pi_0}
        & 96.4 & 96.4 & 93.0 & 81.6 & 91.9
        & 12.6 & 0.0 & 5.8 & 6.1 \\

        & $\pi_{0.5}$~\cite{pi_0.5}
        & \best{99.0} & \best{98.0} & \best{97.0}
        & \best{91.6} & \best{96.4}
        & \best{34.4} & \best{0.6} & \best{40.4}
        & \best{25.1} \\

        & MolmoAct~\cite{Molmoact}
        & 86.8 & 93.8 & 78.6 & 74.6 & 83.5
        & 0.4 & 0.0 & 22.6 & 7.7 \\
        \midrule

        \multirow{6}{*}{\textit{Non-Unified WAMs}}
        & DreamVLA~\cite{DreamVLA}
        & 97.5 & 94.0 & 89.5 & 89.5 & 92.6
        & 0.0 & 0.0 & 2.2 & 0.7 \\

        & Mimic-Video~\cite{Mimic-video}
        & 94.2 & 96.8 & 90.6 & -- & 93.9
        & 0.0 & 0.0 & 9.0 & 3.0 \\

        & Fast-WAM~\cite{Fast-wam}
        & 96.2 & 99.2 & 95.8 & 93.2 & 96.1
        & 12.6 & 0.0 & 18.0 & 10.2 \\

        & DiT4DiT~\cite{Dit4dit}
        & 98.0 & \best{100.0} & \best{98.8}
        & 97.4 & 98.6
        & 10.4 & 0.0 & 8.6 & 6.3 \\

        & Cosmos-Policy~\cite{Cosmos-policy}
        & 97.4 & 99.8 & 98.2 & 97.4 & 98.2
        & \best{29.2} & 0.0 & 0.2 & 9.8 \\

        & OpenWAM-$\alpha$~\cite{Openwam}
        & \best{99.0} & 99.6 & \best{98.8}
        & \best{98.6} & \best{99.0}
        & 17.4 & 0.0 & \best{49.8} & \best{22.4} \\
        \midrule

& \textbf{VPP2}$^{*}$~\cite{VPP2}
& \best{98.6} & 99.2 & 98.0
& \best{98.0} & \best{98.5}
& 59.8 & 44.0 & 88.6 & 64.1 \\

\rowcolor{liberodreamone}
\cellcolor{white}
& \liberoiteration{1}
& 97.6 & \best{99.8} & \best{98.4}
& 97.6
& \cellcolor{liberointersection}98.4
& \best{94.8} & \best{81.6} & \best{91.8}
& \cellcolor{liberointersection}
  \avgdelta{\best{89.4}}{+25.3} \\

\cmidrule(l){2-11}

& \textbf{Cosmos3-Nano}~\cite{Cosmos-3}
& 96.4 & 98.6 & 93.4 & 90.4 & 94.7
& 7.2 & 0.0 & 7.8 & 5.0 \\

& \makebox[\liberomethodwidth][l]{+ Temporal Ratio~\cite{TR}}
& 96.2 & \best{99.6} & 94.4 & 89.8 & 95.0
& 7.4 & 0.0 & 10.0
& \avgdelta[black]{5.8}{+0.8} \\

& \liberoiteration{1}
& \best{96.6} & 98.8 & 94.4
& \best{92.6} & \best{95.6}
& 34.4 & 1.4 & 39.6
& \avgdelta[black]{25.1}{+20.1} \\

\rowcolor{liberodreamone}
\cellcolor{white}\multirow{-6}{*}{\textit{Unified WAMs}}
& \liberoiteration{2}
& 93.6 & 99.0 & \best{94.6} & 90.8
& \cellcolor{liberointersection}94.5
& \best{38.4} & \best{10.4} & \best{66.0}
& \cellcolor{liberointersection}
  \avgdelta{\best{38.3}}{+33.3} \\

        \bottomrule
    \end{tabular}%
    }

    \sbox0{\liberotabular}
    \resizebox{\textwidth}{!}{\usebox0}%
    \endgroup
\end{table*}

\noindent\textbf{LIBERO Simulation.}
We evaluate in-distribution performance on the four standard LIBERO
suites~\cite{LIBERO} and compositional generalization on three LIBERO-OOD
suites~\cite{LIBERO-OOD}. The training set includes $40$ manipulation tasks, with $50$ expert demonstrations per task.
These OOD suites cover novel spatial relationships, object--goal
compositions, and unseen object categories. Notably, we use disjoint
environment reset seeds for video dreaming and policy evaluation.
Each suite contains $10$ tasks, with $50$ evaluation trials per task.

\medskip
\noindent\textbf{Real-World Franka.}
We use the Cosmos3-DROID dataset~\cite{Cosmos-3,Droid} for Franka robots. We additionally collect in-house demonstrations for $10$ manipulation tasks, covering pick-and-place, stacking, insertion, articulated-object manipulation, and object hanging. Each task has $20$ episodes.
Our real-world evaluation includes $5$ in-distribution tasks and $11$
out-of-distribution tasks. The OOD tasks cover both
novel object--goal compositions and entirely new
scenes unseen during training, with multiple candidate objects and receptacles.
Each task is evaluated over $10$ real-world
trials.

We include additional details in Appendix~\textcolor{cvprblue}{\ref*{sec:appendix-experimental-details}}.

\subsection{Main Results}
\label{sec:main-results}

\begin{figure*}[t]
    \centering
    \includegraphics[width=\textwidth]{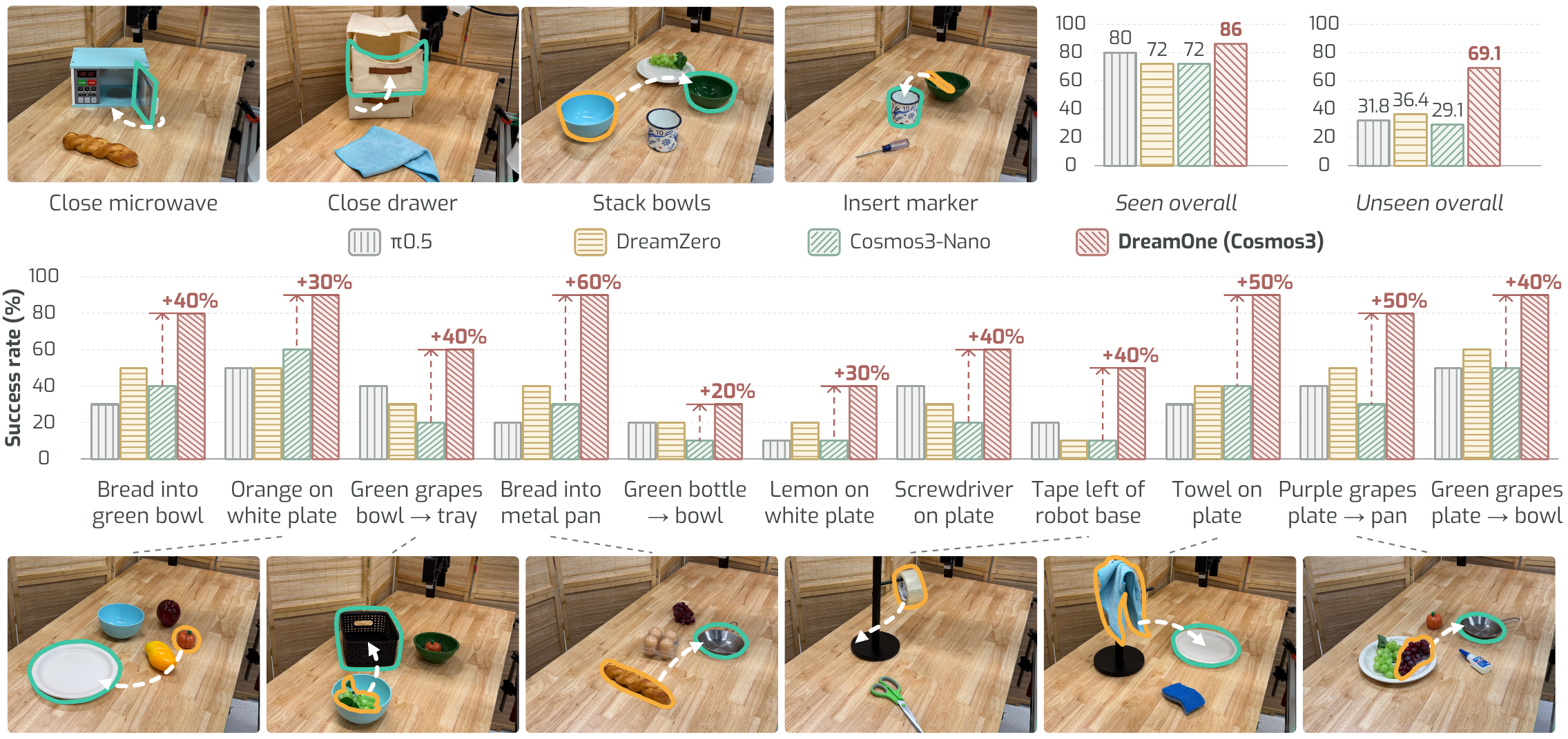}
    \captionsetup{skip=3pt}
    \caption{\textbf{Real-world Franka manipulation results.}
    We compare \ours applied to Cosmos3-Nano with $\pi_{0.5}$~\cite{pi_0.5}, DreamZero~\cite{DreamZero} and Cosmos3-Nano~\cite{Cosmos-3} on $5$ seen and $11$ unseen tasks, with $10$ trials per task. The top row shows representative seen task scenes and average seen and unseen success rates. The middle and bottom rows show unseen-task success rates and corresponding representative scenes.}
    \label{fig:real-world-main}
    \vspace{-7pt}
\end{figure*}

Table~\ref{tab:libero-main-results} and Fig.~\ref{fig:real-world-main}
present a systematic comparison of \ours and baseline methods in both simulation and real-world
settings. We summarize our key findings.

\medskip
\noindent\textbf{\ours enhances generalization in native unified models
without external supervision.}
As shown in Table~\ref{tab:libero-main-results}, most VLA and WAM
baselines achieve strong in-distribution performance but struggle with
compositional OOD tasks.
In contrast, applying \ours to Cosmos3-Nano yields substantial gains in average OOD success rate by $\mathbf{+20.1\%}$ after
a single iteration.
Importantly, the model maintains its in-distribution performance,
indicating that improved generalization does not compromise existing capabilities.
Similarly, on real-world Franka tasks shown in Fig.~\ref{fig:real-world-main}, \ours improves
average success on unseen tasks by $\mathbf{+40\%}$ over base model,
outperforming both $\pi_{0.5}$ and DreamZero.

\medskip
\noindent\textbf{Iterative self-improvement yields further gains on unseen tasks.}
A second iteration of \ours boosts Cosmos3-Nano's average OOD success rate
from $25.1\%$ to $38.3\%$, resulting in a cumulative gain of
$\mathbf{+33.3\%}$.
Notably, \texttt{libero-goal-ood} improves by $\mathbf{+26.4\%}$ over the first iteration, suggesting that iterative distillation of high-quality
dreamed videos further enhances unseen-task generalization.

\medskip
\noindent\textbf{\ours extends to WAMs paired with external multimodal models.}
To examine \ours across different world-action modeling paradigms, we
evaluate VPP2$^{*}$, a unified system that combines an
IDM-based WAM which does not natively support video understanding\footnote{Note that the baseline performance gap between
VPP2$^{*}$ and Cosmos3-Nano does not necessarily reflect differences
between their modeling paradigms, given their distinct architectures and
pretraining.} with a multimodal model for language
augmentation and video filtering. Table~\ref{tab:libero-main-results} shows that
applying \ours to VPP2$^{*}$ improves average OOD success from $64.1\%$ to
$89.4\%$ ($\mathbf{+25.3\%}$).
Our main goal is to illustrate the
broader applicability of \ours to a diverse family of models. It also shows that \ours can leverage advances in both generation and understanding capabilities of multimodal models for self-improvement.
Section~\ref{sec:generality-video-only-adaptation} further examines video-only finetuning for other WAM architectures.

\medskip
\noindent\textbf{\ours enables data- and training-efficient test-time finetuning.}
At test time, \ours is highly data-efficient, as it requires no additional expert
demonstrations or external reward supervision. 
Beyond data efficiency, across LIBERO and real-world Franka experiments, empirically, \ours also enables adaptation using only a fraction of the baseline training steps, therefore being training-efficient. Specifically, Cosmos3-Nano requires only $\mathbf{20\%}$ of the baseline training steps on both LIBERO ($1$K vs. $5$K) and real-world experiments
($0.6$K vs. $3$K).
Similarly, VPP2$^{*}$ uses only $\mathbf{20\%}$ and $\mathbf{13.3\%}$ of its
baseline video and action training steps, respectively when performing test-time finetuning.

\ours also supports joint
training from scratch with dreamed videos, eliminating the
need for a separate finetuning stage. More details are in Appendices~\textcolor{cvprblue}{\ref*{sec:appendix-implementation-details}}
and~\textcolor{cvprblue}{\ref*{sec:appendix-training-settings}}.

We also provide analyses of ID-only continued finetuning, language augmentation training baseline, and additional experiments in Appendix~\textcolor{cvprblue}{\ref*{sec:appendix-additional-experiments}}.

\subsection{Ablation Studies}
\label{sec:analytic-results}

To understand the ingredients of self-improvement, we
examine the effects of video source, language instructions, and reward-based video filtering, as shown in
Table~\ref{tab:self-improvement-ablations}.

\begin{table}[tp]
    \centering
    \captionsetup{skip=6pt}
    \caption{\textbf{Ablation study of \ours.}
    The first row shows \ours Iteration 1 on Cosmos3-Nano. $\checkmark$ indicates the
    same component as the default. \textit{Expert} denotes videos from
    expert-policy rollouts, \textit{Original} denotes original task
    instructions, and \textit{Random} and \textit{Human} refer to random video
    selection and human judgments.}
    \label{tab:self-improvement-ablations}
    \begingroup
    \fontsize{8.842}{10.61}\selectfont
    \setlength{\tabcolsep}{1.1pt}
    \renewcommand{\arraystretch}{1.08}
    \newcommand{\ablationtabular}{%
    \begin{tabular}{@{\hspace{\tabcolsep}}*{8}{c}@{\hspace{\tabcolsep}}}
        \toprule
        \multicolumn{3}{c}{\textbf{Components}}
        & \textbf{ID} & \multicolumn{4}{c}{\textbf{OOD}} \\
        \cmidrule(lr){1-3} \cmidrule(lr){4-4} \cmidrule(lr){5-8}
        \textbf{Video} & \textbf{Caption} & \textbf{Reward}
        & \textbf{Avg.} & \textbf{Spatial} & \textbf{Object} & \textbf{Goal} & \textbf{Avg.} \\
        \midrule
        Generated & Detailed & Self & \textbf{95.6} & 34.4 & 1.4 & 39.6 & \textbf{25.1} \\
        \midrule
        Expert & $\checkmark$ & $\checkmark$ & \textbf{95.8} & 51.2 & 17.6 & 84.4 & \cellcolor[HTML]{F2D8AD}\textbf{51.1} \\
        $\checkmark$ & Original & $\checkmark$ & \textbf{96.5} & 32.6 & 0.0 & 25.4 & \cellcolor[HTML]{FAEFDC}\textbf{19.3} \\
        $\checkmark$ & $\checkmark$ & Random & \textbf{95.2} & 8.8 & 1.2 & 22.6 & \cellcolor[HTML]{FDF9F0}\textbf{10.9} \\
        $\checkmark$ & $\checkmark$ & Human & \textbf{96.4} & 31.8 & 10.0 & 61.8 & \cellcolor[HTML]{F6E3C5}\textbf{34.5} \\
        \bottomrule
    \end{tabular}%
    }
    \sbox0{\ablationtabular}
    \addtolength{\tabcolsep}{\dimexpr(\columnwidth-\wd0)/16\relax}
    \ablationtabular
    \endgroup
    \vspace{-4pt}
\end{table}

\medskip
\noindent\textbf{Real rollout videos reveal the upper bound for self-improvement.}
Since \ours relies on self-generated videos, we investigate the potential
benefits of higher-quality visual supervision. In particular, we collect
successful rollout videos on LIBERO-OOD from separately trained policies, each
capable of solving a subset of unseen tasks (see
Appendix~\textcolor{cvprblue}{\ref*{sec:appendix-expert-policy-videos}} for details).
We then replace the filtered dreamed videos with the
expert-policy rollout videos for finetuning.
With expert videos, average OOD success rises from $25.1\%$ to $51.1\%$
($+26.0\%$ increase), suggesting an ``upper bound'' for self-improvement with higher-quality videos.

\medskip
\noindent\textbf{Language augmentation improves video dreaming.}
Detailed language descriptions help video models better capture task semantics and generate more
faithful visual demonstrations. Using the original task instructions
instead reduces average OOD success from
$25.1\%$ to $19.3\%$, with a particularly large drop on
\texttt{libero-goal-ood} ($14.2\%$ reduction).
This indicates that language augmentation improves video generation and
benefits subsequent video-action learning.

\medskip
\noindent\textbf{Reward model matters, but video quality remains the key bottleneck.}
We also study the impact of reward quality on self-improvement.
Compared with self-rewarding using Cosmos3-Nano, random video selection
decreases average OOD success from $25.1\%$ to $10.9\%$, while human
judgments improve it to $34.5\%$.
These results imply that unified models can meaningfully evaluate their video generation capabilities.
However, expert videos yield a considerably larger improvement
($+26.0\%$) than human judgments ($+9.4\%$), highlighting the importance
of prioritizing video generation quality to advance self-improving unified
models.

\begin{figure*}[!t]
    \centering
    \includegraphics[width=\textwidth]{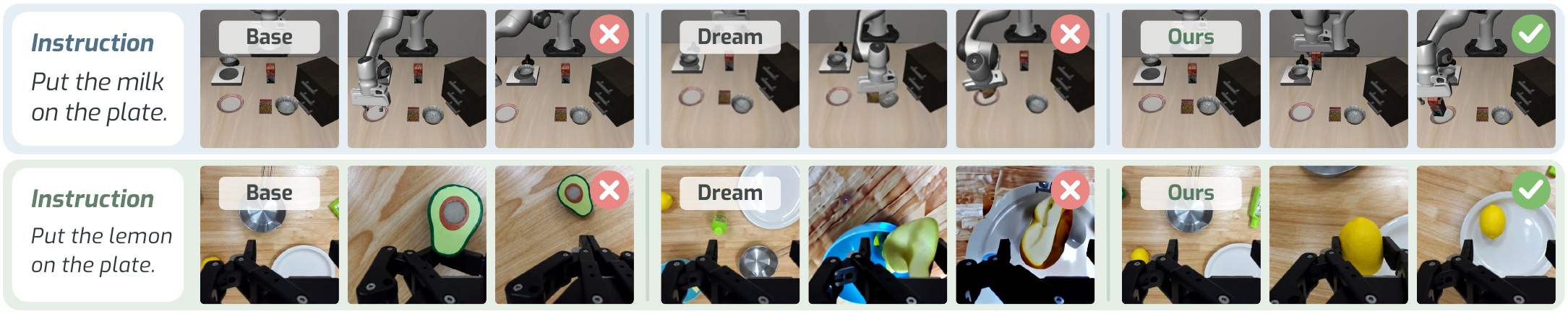}
    \captionsetup{skip=3pt}
    \caption{\textbf{\ours generalizes when both the base policy and dreamed videos fail.}
    We show examples in simulation (top) and real-world Franka manipulation (bottom).
    Base and Ours denote policy rollouts before and after self-improvement, while Dream denotes a generated video.
    Although neither task has selected videos, \ours generalizes through visual supervision from other dreamed tasks.}
    \label{fig:case-study-regularization}
    \vspace{-4pt}
\end{figure*}

\begin{figure}[!t]
    \centering
    \captionsetup{skip=3.5pt}
    \captionsetup[subfigure]{justification=centering,skip=0.5pt,belowskip=0pt}
    \begin{subfigure}[t]{0.5\columnwidth}
        \centering
        \includegraphics[width=\linewidth]{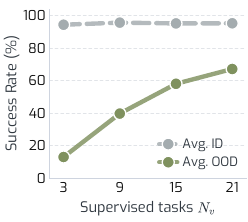}
        \caption{Performance Scaling\\with Video Supervision}
        \label{fig:video-scaling-overall}
    \end{subfigure}%
    \begin{subfigure}[t]{0.5\columnwidth}
        \centering
        \includegraphics[width=\linewidth]{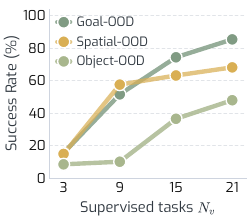}
        \caption{Fine-Grained Results\\on LIBERO-OOD}
        \label{fig:video-scaling-ood}
    \end{subfigure}
    \par\smallskip
    \begin{subfigure}[t]{\columnwidth}
        \centering
        \includegraphics[width=\linewidth]{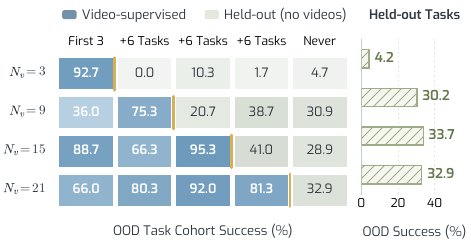}
        \caption{Generalization to Held-Out OOD Tasks}
        \label{fig:video-scaling-heldout}
    \end{subfigure}
    \caption{\textbf{Scaling property of video-only finetuning with Cosmos3-Nano on LIBERO-OOD.}
    In (c), we start with $3$ video-supervised OOD tasks and add $6$ per
    stage ($N_v=3,9,15,21$).
    The remaining $9$ tasks never receive video supervision.
    Right bars show average success over the $30-N_v$ held-out tasks
    at each stage.}
    \label{fig:video-scaling}
    \vspace{-7pt}
\end{figure}

\begin{figure*}[!t]
    \centering
    \begin{minipage}[t]{\columnwidth}
        \centering
        \vspace{0pt}
        \includegraphics[width=\linewidth]{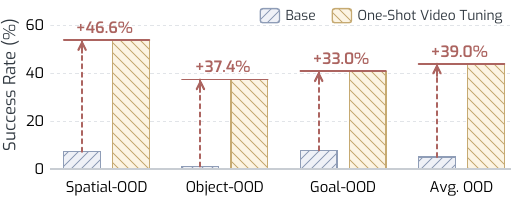}
        \captionsetup{skip=3.5pt}
        \caption{\textbf{One-shot video-only finetuning.}
        We use one video per task ($N_v=21$) and evaluate on all $30$ LIBERO-OOD tasks.}
        \label{fig:one-shot-video-tuning}
    \end{minipage}\hfill
    \begin{minipage}[t]{\columnwidth}
        \centering
        \vspace{0pt}
        \includegraphics[width=\linewidth]{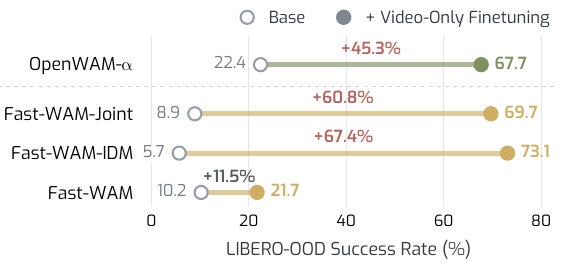}
        \captionsetup{skip=3.5pt}
        \caption{\textbf{Video-only finetuning beyond unified models.}
        Average OOD success before and after finetuning OpenWAM-$\alpha$ and three
        Fast-WAM variants on LIBERO ($N_v=21$).}
        \label{fig:video-finetuning-generality}
    \end{minipage}
    \vspace{-7pt}
\end{figure*}

\subsection{Data Efficiency and Cross-Task Generalization}
\label{sec:self-improvement-findings}

\noindent\textbf{One dream is enough.}
Our real-world Franka experiments perform
video dreaming using \textit{only one scene} per task. By contrast, our LIBERO experiments generate $50$ candidates per task.
During evaluation,
we vary object placements and introduce distracting objects, such as replacing
the butter and mug with different fruits, as shown by an example in
Appendix~\textcolor{cvprblue}{\ref*{sec:appendix-real-world-franka}}. Despite these changes, Cosmos3-Nano
consistently completes the tasks after applying \ours.
Meanwhile, we found that the video model can still generate diverse videos for the same initial state.
These observations suggest that video-only self-improvement goes beyond
memorizing specific dreamed trajectories, helping the model really ground task
semantics in new visual contexts to guide action prediction.
We further quantify this in Section~\ref{sec:one-shot-video-finetuning}.

\medskip
\noindent\textbf{Video-only finetuning improves cross-task generalization.}
We observe that \ours improves performance on unseen tasks even when both the baseline policy and the video generator fail, leaving no successfully filtered videos for those tasks. For example, on the
\texttt{libero-spatial-ood} task \textit{``put the milk on the plate''}, the
post-trained Cosmos3-Nano policy achieves $0\%$ success, and no
generated videos for this task are selected. Surprisingly, video-only
finetuning on dreamed videos from other tasks increases its success rate
to $48\%$, despite the lack of direct supervision at all.
A similar effect emerges in real-world task
\textit{``put the lemon on the white plate''}: no dreamed videos are selected,
yet \ours improves success from $10\%$ to $40\%$.
This finding implies a potential regularization effect of video-only
supervision, which may help the model learn more transferable visual
representations.
We further quantify this emergent generalization in
Section~\ref{sec:scaling-video-only-supervision}.

\section{Understanding Video-Only Training}
\label{sec:analyses}

Our findings suggest that video-only supervision may offer benefits beyond test-time self-improvement of WAMs. To better understand its broader implications, we systematically investigate four key questions: (1) \textit{Task scaling}: How does video-only learning scale with the number of supervised tasks? (2) \textit{Data efficiency}: How much video supervision is needed per task? (3) \textit{Action supervision}: Does additional action supervision benefit policy learning? (4) \textit{Model architecture}: How do different world-action modeling paradigms influence the effectiveness? To isolate these effects from the quality of dreamed videos, in this section, we conduct controlled experiments using expert rollout videos as a proxy for high-quality visual supervision.

\subsection{Scaling Task Diversity}
\label{sec:scaling-video-only-supervision}

To study how video-only finetuning scales with task diversity, we use successful rollout videos from expert policies (see Appendix~\textcolor{cvprblue}{\ref*{sec:appendix-expert-policy-videos}} for how we obtained them) for video-only finetuning. Specifically, we progressively increase the
number of video-supervised unseen tasks to $N_v\in\{3,9,15,21\}$.
These supervised tasks are evenly distributed across the three suites on
LIBERO-OOD.

As shown in Fig.~\ref{fig:video-scaling}, average OOD success improves \textit{monotonically} from $13.1\%$ to $67.2\%$ as the
number of supervised tasks increases, while in-distribution
performance remains stable at around $95\%$.
This trend holds across all three suites.

More interestingly, Fig.~\ref{fig:video-scaling-heldout} shows a sharp
emergence of cross-task generalization as video-only finetuning scales.
To examine transfer beyond directly supervised tasks, we evaluate the
remaining $30-N_v$ OOD tasks for each $N_v$.
With $3$ supervised tasks, improvements are largely confined to
those tasks, with held-out success of just $4.2\%$.
However, increasing $N_v$ to $9$ raises held-out success dramatically to $30.2\%$.
These results suggest a critical-mass effect: \textit{cross-task generalization
remains limited with sparse video supervision, but emerges
sharply once task diversity reaches sufficient scale.}

\subsection{Minimizing Per-Task Supervision}
\label{sec:one-shot-video-finetuning}

While increasing task diversity improves generalization, effective
video-only finetuning may not require extensive supervision on a single task.
Here, we consider a challenging one-shot scenario, using
\textit{only one} successful rollout video per task for $N_v=21$.
Notably, finetuning with just $21$ videos improves average OOD
success from $5.0\%$ to $44.0\%$, with substantial gains across all three
OOD suites, as illustrated in Fig.~\ref{fig:one-shot-video-tuning}.
These results show the \textit{remarkable data efficiency} of video-only
finetuning, suggesting that strong generalization can be
achieved without additional videos covering diverse scenes or execution
trajectories for each task.

\subsection{Additional Action Supervision}
\label{sec:action-supervision}

The effectiveness of video-only finetuning raises a natural question: can additional action supervision further improve generalization to unseen tasks (LIBERO-OOD)? Here, we focus on the setting where the model has already been trained on video-action demonstrations from the same robot embodiment and environment (LIBERO). In particular, we compare video-only and video-action finetuning at
$N_v=21$, using the same rollout videos and adding paired action labels only in the latter. Table~\ref{tab:ood-supervision-comparison} shows that
additional action supervision does not lead to further improvements in
unseen-task generalization, with average success remaining nearly
identical: $67.2\%$ and $67.7\%$. Therefore, when the video
model can capture generalization to unseen objects, goals, or novel
compositions, and the tasks rely on previously learned manipulation
actions, \textit{video-only finetuning can achieve generalization comparable to
paired video-action finetuning.}

\begin{table}[!t]
    \centering
    \vspace{-28pt}
    \caption{\textbf{Comparison of video-only and video-action supervision.}
    Video-only finetuning uses OOD videos, whereas video-action finetuning
    also incorporates corresponding action trajectories.}
    \label{tab:ood-supervision-comparison}
    \begingroup
    \fontsize{8.842}{10.61}\selectfont
    \setlength{\tabcolsep}{1.5pt}
    \renewcommand{\arraystretch}{1.03}
    \begin{tabular*}{\columnwidth}{@{\extracolsep{\fill}}clccccc@{}}
        \toprule
        \multirow{2}{*}{$N_v$}
        & \multicolumn{1}{c}{\multirow{2}{*}{\textbf{Supervision}}}
        & \textbf{LIBERO} & \multicolumn{4}{c}{\textbf{LIBERO-OOD}} \\
        \cmidrule(lr){3-3} \cmidrule(lr){4-7}
        & & \textbf{Avg. ID} & \textbf{Spatial} & \textbf{Object}
        & \textbf{Goal} & \textbf{Avg. OOD} \\
        \midrule
        21 & Video Only & \textbf{95.3} & 68.2 & 48.0 & 85.4 & \textbf{67.2} \\
        21 & Video + Action & \textbf{94.1} & 67.8 & 54.0 & 81.2 & \textbf{67.7} \\
        \bottomrule
    \end{tabular*}
    \endgroup
    \vspace{-5pt}
\end{table}

\subsection{Architectural Generality}
\label{sec:generality-video-only-adaptation}

We further investigate whether video-only
finetuning extends to diverse
world-action model architectures and training paradigms. We extend our
evaluation to OpenWAM-$\alpha$~\cite{Openwam}, and three
Fast-WAM variants~\cite{Fast-wam}: Fast-WAM-Joint jointly generates videos
and actions; Fast-WAM-IDM conditions action prediction on generated future
videos; the original Fast-WAM predicts actions without explicit
future-video generation at inference.

Our results in Fig.~\ref{fig:video-finetuning-generality} reveal two key
insights: (1) \textit{Video-only finetuning is broadly effective across
different architectures.} All four models benefit from additional visual
supervision, with improvements ranging from $+11.5\%$ to $+67.4\%$.
(2) \textit{Explicit future-video coupling plays an important role in
generalization.} Fast-WAM-Joint and Fast-WAM-IDM achieve gains of $60.8\%$
and $67.4\%$, respectively, compared to only $11.5\%$ for the original
Fast-WAM. This provides evidence that video-conditioned
action prediction facilitates the transfer of visual supervision into
improved robot policies.

\section{Related Works}
\label{sec:related-works}

\noindent\textbf{World-Action Models and Unified Models.}
While vision-language-action (VLA) models~\cite{pi_0,pi_0.5,Rt-2,Openvla,Molmoact} advance robotic control, world-action models (WAMs)~\cite{DreamVLA,DreamZero,Cosmos-policy,Lingbot-VA,GR00T2,GR-1,GR-2} have
emerged as a family of robotic foundation models that leverage world knowledge prediction and video
pretraining to improve policy learning.
Existing WAMs follow different video-action modeling paradigms.
Video-then-action approaches~\cite{VPP,VPP2,Mimic-video,UniversalPolicies,GenieEnvisioner,Video2act} first predict future videos and subsequently
derive actions from the generated videos or their
representations, while joint approaches~\cite{UWM,DreamZero,Cosmos-policy,Fast-wam,Dit4dit,VideoPolicy} model
video generation and action prediction
together.
More recently, unified WAMs~\cite{Cosmos-3,UniWAM,Internvla-a1,Motus} further integrate multimodal comprehension
and generation with robot action prediction.

\medskip
\noindent\textbf{Test-Time Self-Improvement in Robot Learning.}
Robotic self-improvement~\cite{Robocat,Daydreamer} aims to improve policies through self-collected or
self-generated experience, reducing reliance on expert data.
One line of work leverages real-world interactions~\cite{RoboTTT,SILVR,Vlaw,ProbeLearnDistill},
with recent self-improving agents refining robot policies from
execution feedback~\cite{ENPIRE,ASPIRE}. However, acquiring such experience can
be expensive. Alternatively, another line of work simulates action-conditioned rollouts~\cite{Dreamer,Rise,Wmpo,Motus2} with world models or
generates synthetic video-action trajectories for
self-training~\cite{Dreamgen,Ctrl-world,EVO-WAM}. In contrast, \ours enables
\textit{video-only} self-improvement without external supervision at test time.

\section{Conclusions}
\label{sec:conclusions}

We introduce \ours, a test-time self-improvement framework
that enables unified WAMs to improve robot policies without additional action
demonstrations. \ours offers a new perspective on scaling policy
generalization by leveraging intrinsic capabilities in unified models. Our findings imply that video generation
goes beyond predicting how the physical world evolves, providing rich
visual supervision that captures object interactions and goal-directed state transitions that benefit
generalizable robot learning.

{
    \small
    \bibliographystyle{ieeenat_fullname}
    \bibliography{main}
}

\begingroup
\makeatletter
\def\@extra@b@citeb{.supp}
\def\@extra@binfo{.supp}
\immediate\write\@auxout{\string\gdef\string\@extra@binfo{.supp}}
\makeatother
\begin{bibunit}[ieeenat_fullname]
\clearpage
\setcounter{page}{1}
\onecolumn
\begingroup
\ifdefined\nolinenumbers
  \nolinenumbers
\fi
\hypersetup{linkcolor=black}
\color{black}
\begin{center}
    {\Large\textbf{\thetitle}\par}
    \vspace{0.6em}
    {\Large Appendix\par}
\end{center}
\vspace{0.8em}
\noindent\hspace*{0.04\textwidth}%
\begin{minipage}{0.92\textwidth}
\fontsize{10}{15}\selectfont
\setlength{\parindent}{0pt}
\setlength{\parskip}{0pt}
{\large\bfseries Contents}\hfill{\small\itshape Page}\par
\vspace{5pt}
\hrule height 0.45pt
\vspace{10pt}
\newcommand{\suppcontentsgroup}[2]{%
    \noindent{\fontsize{10.5}{15}\selectfont\bfseries
        \hyperref[#1]{#2}\hfill\hyperref[#1]{\pageref*{#1}}}\par
    \vspace{3pt}}
\newcommand{\suppcontentsentry}[3]{%
    \noindent\hspace*{#1}%
    \ifdim#1>20pt\relax
        {\fontsize{9.5}{15}\selectfont\hyperref[#2]{#3}}%
    \else\hyperref[#2]{#3}\fi
    \nobreak\hspace{0.6em}%
    {\fontsize{6}{6}\selectfont\leaders\hbox to 0.55em{\hss.\hss}\hfill}%
    \nobreak\hspace{0.6em}\hyperref[#2]{\pageref*{#2}}\par}
\suppcontentsgroup{sec:appendix-method-details}{A. Self-Improvement Details}
\suppcontentsentry{12pt}{sec:appendix-instruction-augmentation}{A.1. Instruction Augmentation}
\suppcontentsentry{12pt}{sec:appendix-video-dreaming}{A.2. Video Dreaming}
\suppcontentsentry{24pt}{sec:appendix-video-generator-adaptation}{A.2.1. Video Generator Adaptation}
\suppcontentsentry{24pt}{sec:appendix-video-sampling}{A.2.2. Video Sampling}
\suppcontentsentry{12pt}{sec:appendix-video-filtering}{A.3. Self-Rewarded Video Filtering}
\suppcontentsentry{12pt}{sec:appendix-implementation-details}{A.4. Test-Time Finetuning}
\suppcontentsentry{12pt}{sec:appendix-iterative-self-improvement}{A.5. Iterative Self-Improvement}
\vspace{10pt}
\suppcontentsgroup{sec:appendix-experimental-details}{B. Additional Experimental Details}
\suppcontentsentry{12pt}{sec:appendix-real-world-details}{B.1. Datasets}
\suppcontentsentry{12pt}{sec:appendix-baseline-evaluation}{B.2. Baseline Evaluation}
\suppcontentsentry{12pt}{sec:appendix-libero-simulation}{B.3. LIBERO Simulation}
\suppcontentsentry{12pt}{sec:appendix-expert-policy-videos}{B.4. Expert-Policy Rollout Videos}
\suppcontentsentry{12pt}{sec:appendix-real-world-franka}{B.5. Real-World Franka}
\suppcontentsentry{24pt}{sec:appendix-hardware-setup}{B.5.1. Hardware Setup}
\suppcontentsentry{24pt}{sec:appendix-evaluation-protocol}{B.5.2. Evaluation Tasks and Protocol}
\suppcontentsentry{24pt}{sec:appendix-evaluation-scenes}{B.5.3. Dreaming and Evaluation Scenes}
\suppcontentsentry{12pt}{sec:appendix-computational-budget}{B.6. Computational Budget}
\vspace{10pt}
\suppcontentsgroup{sec:appendix-additional-experiments}{C. Additional Experimental Results}
\suppcontentsentry{12pt}{sec:appendix-id-only}{C.1. ID-Only Continued Finetuning}
\suppcontentsentry{12pt}{sec:appendix-language-augmentation-training}{C.2. Language Augmentation Finetuning}
\suppcontentsentry{12pt}{sec:appendix-training-settings}{C.3. Does the Finetuning Strategy Matter?}
\suppcontentsentry{12pt}{sec:appendix-more-experiments}{C.4. Do Dreamed Actions Help?}
\vspace{10pt}
\suppcontentsgroup{sec:appendix-complete-results}{D. Detailed Evaluation Results}
\suppcontentsentry{12pt}{sec:appendix-franka-complete-results}{D.1. Real-World Franka Results}
\suppcontentsentry{12pt}{sec:appendix-video-scaling}{D.2. Video Scaling Behaviors}
\suppcontentsentry{12pt}{sec:appendix-generality-results}{D.3. Video-Only Finetuning across Architectures}
\suppcontentsentry{12pt}{sec:appendix-self-rewarding-analysis}{D.4. Self-Rewarding Analysis}
\vspace{10pt}
\suppcontentsgroup{sec:appendix-future-work-limitations}{E. Future Works and Limitations}
\vspace{10pt}
\suppcontentsgroup{sec:appendix-references}{References}
\end{minipage}
\clearpage
\endgroup

\newcommand{\supplementaryoverview}{%
    The appendix is organized as follows.
    Appendices~\ref{sec:appendix-method-details} and~\ref{sec:appendix-experimental-details}
    detail our method and experimental setup.
    Appendix~\ref{sec:appendix-additional-experiments} presents additional ablations that isolate the gains
    from video-only finetuning by controlling for extra training and language augmentation.
    We also compare finetuning strategies and evaluate whether incorporating dreamed action
    supervision provides additional benefits.
    Appendices~\ref{sec:appendix-complete-results} and~\ref{sec:appendix-future-work-limitations}
    report detailed results and discuss future works.}
\begingroup
\renewcommand{\maketitlesupplementary}{%
    \newpage
    \twocolumn[\centering\Large\textbf{\thetitle}\\\vspace{1.8em}]}
\maketitlesupplementary
\endgroup
\appendix

\noindent\supplementaryoverview\par

\section{Self-Improvement Details}
\label{sec:appendix-method-details}

\subsection{Instruction Augmentation}
\label{sec:appendix-instruction-augmentation}

\definecolor{instructionpromptborder}{HTML}{B5CADA}
\tcbset{instructionprompt/.style={
    enhanced, breakable,
    colback=linecolor1, colframe=instructionpromptborder,
    boxrule=0.65pt, arc=2pt,
    left=7pt, right=7pt, top=4pt, bottom=4pt,
    before skip=5pt, after skip=5pt,
    fontupper=\fontsize{8}{9}\selectfont\ttfamily,
    before upper={\raggedright}
}}

We use the vision--language component of the unified WAM to augment task
instructions, conditioned on the initial observation $o_0$ and the original
instruction $\ell$.
A two-stage procedure generates $K$ detailed descriptions
$\{\ell'_k\}_{k=1}^{K}$: the model first produces a visually grounded
structured plan, then converts it into a caption for video generation.

\medskip
\noindent\textbf{Stage 1: Visually grounded planning.}
The initial image is provided with the following text prompt.
The following prompt is used for LIBERO. For real-world Franka tasks,
we adjust the view description to match the image layout.
The model returns a structured JSON response specifying the task goal,
target object, destination, and action sequence.

\begin{tcolorbox}[instructionprompt]
Plan the requested manipulation from the initial image.
The left panel is the third-person view. The right panel is the wrist view of
the same single-arm robot, not another robot. Use the third-person view for
spatial references.
\par\smallskip
Preserve the instruction's object, operation, spatial qualifiers, and final goal.
Use visible appearance or nearby objects to distinguish the target when helpful.
Omit uncertain visual details; never substitute another object or invent objects.
Describe the necessary actions through completion. Do not turn opening, closing,
or pushing into pick-and-place.
\par\smallskip
Return only JSON with four brief string fields:
\{\newline
"task\_goal":"...",\newline
"target\_object":"...",\newline
"destination":"...",\newline
"action\_sequence":"..."\newline
\}
\par\smallskip
For a task without a separate placement, destination is "not applicable".
No coordinates, timestamps, scores, or explanations.
\par\smallskip
Instruction: \{original\_instruction\}
\end{tcolorbox}

\medskip
\noindent\textbf{Stage 2: Caption generation.}
Based on the visually grounded plan from Stage~1, this stage
elaborates the intended manipulation process into detailed captions
to provide richer conditions for video generation.
The model generates captions solely from the original instruction and structured plan, without additional visual input.
The resulting captions serve as the
$K$ augmented descriptions used to condition video dreaming.

\begin{tcolorbox}[instructionprompt]
Write one caption of 30-60 words for a robot video.
Use the original instruction and structured plan below. The original instruction
takes precedence if the plan conflicts with it. Describe the single robot
gripper's necessary actions in order through the requested final state.
Preserve the target object, destination, operation, and spatial qualifiers.
Include useful grounded details, but add no new objects, locations, actions,
or visual attributes.
\par\smallskip
Return only one line, without JSON, lists, or explanations.
End with: "The video shows a third-person view and a wrist-camera view."
\par\smallskip
Original instruction: \{original\_instruction\}
Structured plan: \{stage1\_json\}
\end{tcolorbox}

In our experiments, we independently sample $K=2$ captions per instruction for \textit{both seen and unseen tasks},
conditioned on the same original instruction and structured plan.

\subsection{Video Dreaming}
\label{sec:appendix-video-dreaming}
\subsubsection{Video Generator Adaptation}
\label{sec:appendix-video-generator-adaptation}
To improve video generation for unseen tasks, we finetune the video generator using LoRA~\cite{Lora} on \textit{seen-task} expert videos.
For Cosmos3-Nano, we independently
adapt the original pretrained model using only videos from $\mathcal{D}_0$,
paired with the original instructions and augmented descriptions. We follow
the native video flow-matching objective, without using action supervision from seen tasks.
VPP2$^{*}$ skips this adaptation step and directly reuses
the video generator obtained during baseline training.

Video generator adaptation is a lightweight, one-time preparation stage
shared across unseen tasks. We update only $30.7$M parameters,
corresponding to $0.2\%$ of those updated by full finetuning of the baseline
video backbone. With a global batch size of $64$, video adaptation processes
only $6.25\%$ as many training examples as standard joint video-action
finetuning ($5$K steps, global batch size $2048$). Within each self-improvement iteration, the same
video generator is then reused across unseen tasks without further
task-specific training.

Table~\ref{tab:video-generator-adaptation} provides the detailed
training configurations. Unless otherwise specified, we follow
the default settings of Cosmos3-Nano.

\begin{table}[t]
    \centering
    \caption{\textbf{Video generator adaptation settings for Cosmos3-Nano.}}
    \label{tab:video-generator-adaptation}
    \begingroup
    \small
    \setlength{\tabcolsep}{3pt}
    \renewcommand{\arraystretch}{1.12}
    \begin{tabular}{@{}p{0.44\columnwidth}p{0.48\columnwidth}@{}}
        \toprule
        \textbf{Setting} & \textbf{Value} \\
        \midrule
        LoRA rank / alpha & $32$ / $32$ \\
        Trainable parameters (\%) & $0.2\%$ \\
        Global batch size & $64$ \\
        Learning rate & $5\times10^{-5}$ \\
        Warmup & $2$K steps \\
        Learning-rate schedule & Linear warmup + decay \\
        Training steps & $10$K steps \\
        Optimizer & AdamW \\
        AdamW betas & $\beta_1=0.9$, $\beta_2=0.99$ \\
        AdamW epsilon & $\epsilon=10^{-8}$ \\
        Weight decay & $0.05$ \\
        Language mixing & Original: $50\%$; Caption 1: $25\%$; Caption 2: $25\%$ \\
        CFG condition dropout & $0.1$ \\
        Training objective & Native video flow-matching loss \\
        \bottomrule
    \end{tabular}
    \endgroup
\end{table}

\subsubsection{Video Sampling}
\label{sec:appendix-video-sampling}
For each \textit{unseen task}, we generate $50$ candidate videos
conditioned on the initial observation and $K=2$ augmented
descriptions, using different random seeds. We perform open-loop video
generation. For multi-chunk generation, video chunks are predicted
autoregressively, with each subsequent chunk conditioned on the final
frame of the preceding chunk.
Table~\ref{tab:video-generation-settings} summarizes the sampling
configurations across models and environments.

\begin{table}[t]
    \centering
    \caption{\textbf{Video sampling configurations across models and environments.} AR denotes autoregressive generation.}
    \label{tab:video-generation-settings}
    \begingroup
    \small
    \setlength{\tabcolsep}{1pt}
    \renewcommand{\arraystretch}{1.12}
    \begin{tabular*}{\columnwidth}{@{\extracolsep{\fill}}lccc@{}}
        \toprule
        \multirow{2}{*}{\textbf{Configuration}}
        & \multicolumn{2}{c}{\textbf{LIBERO-OOD}} & \textbf{Real-world} \\
        \cmidrule(lr){2-3} \cmidrule(l){4-4}
        & Cosmos3 & VPP2$^{*}$ & Cosmos3 \\
        \midrule
        Frame rate (FPS) & $20$ & $5$ & $15$ \\
        Frames per chunk & $193$ & $17$ & $33$ \\
        Number of AR chunks & $1$ & $4$ & $6$ \\
        Denoising steps per chunk & $30$ & $30$ & $30$ \\
        \bottomrule
    \end{tabular*}
    \endgroup
\end{table}

\subsection{Self-Rewarded Video Filtering}
\label{sec:appendix-video-filtering}
\noindent\textbf{Evaluation Criteria.}
We leverage the unified WAM's video understanding capability to
evaluate each generated video against its original instruction,
based on five criteria: valid object interaction, initial-object
identity consistency, target-object manipulation, goal-state correctness,
and trajectory continuity.
Object identity is assessed primarily from pre-contact appearance
and spatial context. Goal-state correctness covers the specified destination
and spatial relation for placement tasks and the instructed open or closed
state for articulated objects.
We tolerate minor visual artifacts but reject trajectories exhibiting
clear object mismatches, incorrect goal states, or severe
temporal inconsistencies.

\medskip
\noindent\textbf{Reward Aggregation.}
The model performs a structured assessment of task completion and
manipulation consistency, producing binary judgments for the above
criteria in JSON format. The evaluation prompt adopts a structured format similar to that used
in Stage~1 of Appendix~\ref{sec:appendix-instruction-augmentation}.
We aggregate these judgments into five binary
indicators $c_1,\ldots,c_5\in\{0,1\}$, summarized in
Table~\ref{tab:video-filtering-criteria}. A positive self-reward is assigned
only when both positive conditions are satisfied and no rejection flags
are triggered. Specifically, the reward in Eq.~\textcolor{cvprblue}{\ref*{eq:binary-self-reward}}
is computed as
\begin{equation}
    r=R_\theta(\hat{V},\ell)
    =\mathds{1}\!\left[c_1\land c_2\land\neg(c_3\lor c_4\lor c_5)\right].
    \label{eq:video-filtering-aggregation}
\end{equation}

\begin{table}[t]
    \centering
    \caption{\textbf{Binary indicators used for self-rewarded video filtering.}}
    \label{tab:video-filtering-criteria}
    \begingroup
    \small
    \setlength{\tabcolsep}{3pt}
    \renewcommand{\arraystretch}{1.12}
    \begin{tabular}{@{}cp{0.58\columnwidth}c@{}}
        \toprule
        \textbf{Indicator} & \textbf{Evaluation condition}
        & \textbf{Required} \\
        \midrule
        $c_1$ & Successful target-object manipulation & True \\
        $c_2$ & Correct goal state and spatial relation & True \\
        \midrule
        $c_3$ & Invalid object interaction & False \\
        $c_4$ & Object identity mismatch & False \\
        $c_5$ & Goal-state or trajectory failure & False \\
        \bottomrule
    \end{tabular}
    \endgroup
\end{table}

\subsection{Test-Time Finetuning}
\label{sec:appendix-implementation-details}
During test-time finetuning, both models optimize flow-matching losses for
video and action prediction. For video training, we mix expert videos from
$\mathcal{D}_0$ with filtered dreamed videos from $\mathcal{D}_1^v$ at a $5{:}1$ sampling ratio.
We adopt task-balanced sampling and uniformly sample temporal windows
within each task. Importantly, dreamed videos
provide video-only supervision, while action supervision
is exclusively derived from the original expert demonstrations
in $\mathcal{D}_0$.

\medskip
\noindent\textbf{Cosmos3-Nano.}
We jointly finetune video and action prediction. Video losses are computed
on both expert and dreamed videos, while action losses are applied only to expert demonstrations. On LIBERO, we initialize from the baseline trained for
$5$K steps and finetune for an additional $1$K steps with a global batch size of $2048$.
For real-world Franka tasks, we start from Cosmos3-Nano post-trained on
DROID~\cite{Droid} and our in-house demonstrations (the same data used for
all real-world baselines). We finetune this baseline for $600$ steps with
a global batch size of $512$, compared with its original $3$K training
steps. Thus, finetuning uses $20\%$ of the baseline training steps in both
settings. For both settings, we continue linear learning-rate decay
from the baseline without additional warmup.
Table~\ref{tab:cosmos-policy-finetuning} provides the detailed
configurations.

\medskip
\noindent\textbf{VPP2$^{*}$.}
On LIBERO, Qwen3-VL-235B-A22B-Instruct retains $781$ dreamed videos.
We finetune the video model on these and expert videos for $2$K steps
(global batch $64$), then freeze it and finetune the action module on
the original expert demonstrations alone for $4$K steps (global batch $256$).
Both stages use linear warmup and cosine learning-rate decay.

\begin{table*}[p]
        \centering
    \caption{\textbf{Cosmos3-Nano test-time finetuning configurations.}
    Initial and final learning rates refer to the start and end of the finetuning stage.}
    \label{tab:cosmos-policy-finetuning}
    \begingroup
    \small
    \setlength{\tabcolsep}{3pt}
    \renewcommand{\arraystretch}{1.15}
    \begin{tabular*}{0.92\textwidth}{@{\extracolsep{\fill}}p{0.30\textwidth}>{\raggedright\arraybackslash}p{0.285\textwidth}>{\raggedright\arraybackslash}p{0.285\textwidth}@{}}
        \toprule
        \textbf{Configuration} & \textbf{LIBERO} & \textbf{Real-world Franka} \\
        \midrule
        Initialization & LIBERO-40 baseline ($5$K steps) & DROID + in-house baseline ($3$K steps) \\
        Finetuning steps & $1$K steps & $600$ steps \\
        Expert-to-dreamed sampling ratio & $5{:}1$ & $5{:}1$ \\
        Global batch size & $2048$ & $512$ \\
        Video learning rate (initial / final) & $3.55\times10^{-5}$ / $3.23\times10^{-5}$ & $7.76\times10^{-5}$ / $7.71\times10^{-5}$ \\
        Action learning rate (initial / final) & $1.77\times10^{-4}$ / $1.61\times10^{-4}$ & $3.88\times10^{-4}$ / $3.86\times10^{-4}$ \\
        Learning-rate schedule & Continued linear decay & Continued linear decay \\
        Optimizer & AdamW & AdamW \\
        AdamW betas & $\beta_1=0.9$, $\beta_2=0.99$ & $\beta_1=0.9$, $\beta_2=0.99$ \\
        Weight decay & $0.05$ & $0.05$ \\
        AdamW epsilon & $\epsilon=10^{-8}$ & $\epsilon=10^{-8}$ \\
        Gradient clipping threshold & $1.0$ & $1.0$ \\
        Video / action loss weights & $10$ / $10$ & $10$ / $10$ \\
        CFG condition dropout & $0.1$ & $0.1$ \\
        Training objective & Joint video--action flow matching & Joint video--action flow matching \\
        Video frames / action horizon & $17$ / $16$ & $33$ / $32$ \\
        Frame rate (FPS) & $20$ & $15$ \\
        Action dimension & $10$ & $8$ \\
        \bottomrule
    \end{tabular*}
    \endgroup

    \par\vspace{12pt}
        \centering
    \caption{\textbf{VPP2$^{*}$ test-time finetuning configurations on LIBERO.}
    The video model is frozen during action finetuning. Both stages retain
    their respective flow-matching objectives~\cite{VPP2}. Final learning rates
    are evaluated at the end of each finetuning stage.}
    \label{tab:vpp2-finetuning}
    \begingroup
    \small
    \setlength{\tabcolsep}{3pt}
    \renewcommand{\arraystretch}{1.15}
    \begin{tabular*}{0.92\textwidth}{@{\extracolsep{\fill}}p{0.30\textwidth}>{\raggedright\arraybackslash}p{0.285\textwidth}>{\raggedright\arraybackslash}p{0.285\textwidth}@{}}
        \toprule
        \textbf{Configuration} & \textbf{Video finetuning} & \textbf{Action finetuning} \\
        \midrule
        Initialization & Video-$10$K baseline & Action-$30$K baseline \\
        Video model parameters & Trainable & Frozen \\
        Finetuning steps & $2$K steps & $4$K steps \\
        Finetuning strategy & Video-only full finetuning & Action-module full finetuning \\
        Training data & Expert videos + dreamed videos & Expert demonstrations only \\
        Expert-to-dreamed sampling ratio & $5{:}1$ & --- \\
        Global batch size & $64$ & $256$ \\
        Learning rate (initial / final) & $5.00\times10^{-6}$ / $5.00\times10^{-8}$ & $1.00\times10^{-4}$ / $1.26\times10^{-5}$ \\
        Learning-rate schedule & Linear warmup + cosine decay & Linear warmup + cosine decay \\
        Warmup & $200$ steps & $500$ steps \\
        Learning-rate schedule duration & $2$K steps & $5$K steps \\
        Optimizer & AdamW & AdamW \\
        AdamW betas & $\beta_1=0.9$, $\beta_2=0.999$ & $\beta_1=0.9$, $\beta_2=0.95$ \\
        Weight decay & $0.01$ & $0.01$ \\
        AdamW epsilon & $\epsilon=10^{-8}$ & $\epsilon=10^{-8}$ \\
        Gradient clipping threshold & $1.0$ & $1.0$ \\
        Training objective & Video flow matching & Action flow matching \\
        Video frames / action horizon & $17$ / --- & $17$ / $32$ \\
        Frame rate (FPS) & $5$ & $5$ \\
        Action prediction frequency (Hz) & --- & $20$ \\
        \bottomrule
    \end{tabular*}
    \endgroup

\end{table*}

\clearpage

\noindent These stages require only $20\%$ and $13.3\%$ of the
corresponding baseline training steps ($10$K for video
and $30$K for action).
Table~\ref{tab:vpp2-finetuning} summarizes the configurations for both
stages.

\begin{samepage}
\subsection{Iterative Self-Improvement}
\label{sec:appendix-iterative-self-improvement}
Iterative self-improvement updates the video generator to produce new
candidate videos. Every video-generator training starts from the
same original pretrained model. After the first iteration, each subsequent
iteration retrains the video generator using expert videos from $\mathcal{D}_0$
and the filtered dreamed videos from the preceding iteration,
$\mathcal{D}_{j-1}^v$. The updated generator produces a fresh set of $50$ candidate
videos per unseen task using $K=2$ augmented descriptions. We apply the
same self-rewarding criteria to obtain $\mathcal{D}_j^v$ in every iteration.
\end{samepage}

For policy finetuning, each iteration also starts from the original baseline. For Cosmos3-Nano on LIBERO, this is the baseline trained for
$5$K steps, while other settings follow their respective baseline initializations
in Appendix~\ref{sec:appendix-implementation-details}. Each policy
is finetuned on $\mathcal{D}_0$ and the current iteration's filtered
videos $\mathcal{D}_j^v$, with action supervision only from
$\mathcal{D}_0$. The finetuning step in the same section
apply to each iteration.

\section{Additional Experimental Details}
\label{sec:appendix-experimental-details}

\subsection{Datasets}
\label{sec:appendix-real-world-details}
\noindent\textbf{LIBERO Training Data.}
The four standard LIBERO suites are \texttt{libero-spatial},
\texttt{libero-object}, \texttt{libero-goal}, and \texttt{libero-long}
(also known as \texttt{libero-10})~\cite{LIBERO}. Each suite contains $10$ tasks with $50$ expert
demonstrations per task, yielding a total of $40$ tasks and $2000$
demonstrations before preprocessing.

Each demonstration includes synchronized RGB observations
from a third-person and a wrist-mounted camera,
$8$-dimensional proprioceptive states, $7$-dimensional robot
actions, and task-level language instructions.
For Cosmos3-Nano training, actions are represented by $10$ dimensions:
$3$ for translation, $6$ for rotation, and $1$ for the gripper.
We horizontally concatenate the two camera views. The video resolutions
are $320\times192$ for Cosmos3-Nano and $448\times224$ for VPP2$^{*}$.
For VPP2$^{*}$, each camera view is resized to $224\times224$ before
concatenation.
These demonstrations are used for baseline training
and video generator adaptation.

\medskip
\noindent\textbf{Real-World Franka Data.}
The Cosmos3-DROID dataset ~\cite{Cosmos-3} provides robot
demonstrations from DROID~\cite{Droid} in LeRobot format, comprising
$57639$ successful and $14268$ failed trajectories. Each trajectory includes
RGB observations from two external cameras and one wrist-mounted camera,
along with robot states, actions, and language instructions.
All three cameras capture synchronized $640\times360$ RGB images at $15$ FPS.
We preserve the wrist view at its original resolution and downsample each
external view to $320\times180$. The wrist view is vertically concatenated with the
side-by-side external views, forming
a $640\times540$ composite image.

We additionally collect in-house demonstrations for the $10$ manipulation
tasks listed in Table~\ref{tab:franka-inhouse-training-tasks}, with $20$
episodes per task and $200$ episodes in total.
Our demonstrations follow the same three-camera setup and view composition,
with standard Cosmos image preprocessing. The policy uses
$8$-dimensional proprioceptive states ($7$ joint positions and $1$
gripper state) and $8$-dimensional actions ($7$ absolute joint positions
and $1$ gripper action).

For real-world experiments, we initialize from the released
Cosmos3-Nano-Policy-DROID checkpoint, which was post-trained on successful
trajectories from the Cosmos3-DROID dataset with idle-frame filtering.
We further finetune this model on our in-house demonstrations. The same in-house
training data are used across all real-world baselines.
\begin{table}[t]
    \centering
    \caption{\textbf{In-house Franka training tasks.}
    The dataset comprises $200$ demonstrations across $10$ tasks covering five manipulation categories.}
    \label{tab:franka-inhouse-training-tasks}
    \begingroup
    \fontsize{8.5}{10.2}\selectfont
    \setlength{\tabcolsep}{1pt}
    \renewcommand{\arraystretch}{1.12}
    \begin{tabular*}{\columnwidth}{@{\extracolsep{\fill}}>{\centering\arraybackslash}p{0.29\columnwidth}lc@{}}
        \toprule
        \textbf{Category} & \textbf{Task instruction} & \textbf{Episodes} \\
        \midrule
        \multirow{3}{0.29\columnwidth}{\centering\itshape Pick-and-place}
        & Serve the bread on the plate & $20$ \\
        & Put the purple grapes into the bowl & $20$ \\
        & Place the cherries on the plate & $20$ \\
        \midrule
        \multirow{2}{0.29\columnwidth}{\centering\itshape Stacking}
        & Stack the blue bowl on the green bowl & $20$ \\
        & Stack the cups & $20$ \\
        \midrule
        \textit{Insertion} & Insert the marker into the mug & $20$ \\
        \midrule
        \multirow{2}{0.29\columnwidth}{\centering\itshape Articulated-object manipulation}
        & Close the microwave & $20$ \\
        & Close the top drawer & $20$ \\
        \midrule
        \multirow{2}{0.29\columnwidth}{\centering\itshape Object hanging}
        & Hang the tape & $20$ \\
        & Hang the towel & $20$ \\
        \bottomrule
    \end{tabular*}
    \endgroup
\end{table}

\subsection{Baseline Evaluation}
\label{sec:appendix-baseline-evaluation}
We evaluate baselines using their official checkpoints or our reproductions
of their best-performing configurations. Specifically, we initialize
$\pi_{0.5}$~\cite{pi_0.5}, DreamZero~\cite{DreamZero}, and
Cosmos3-Nano~\cite{Cosmos-3} from their respective released DROID-pretrained
policy checkpoints and post-train each model on the same in-house
demonstrations for the same number of training steps.
As the original TR method~\cite{TR} is developed for a
different video--action architecture, we adapt its
inference-time guidance mechanism to Cosmos3-Nano.
We use the same baseline checkpoint as our method
to isolate the effect of the guidance strategy.

\begin{figure*}[!t]
    \vspace{-3pt}
    \centering
    \captionsetup{skip=3pt}
    \includegraphics[width=\textwidth]{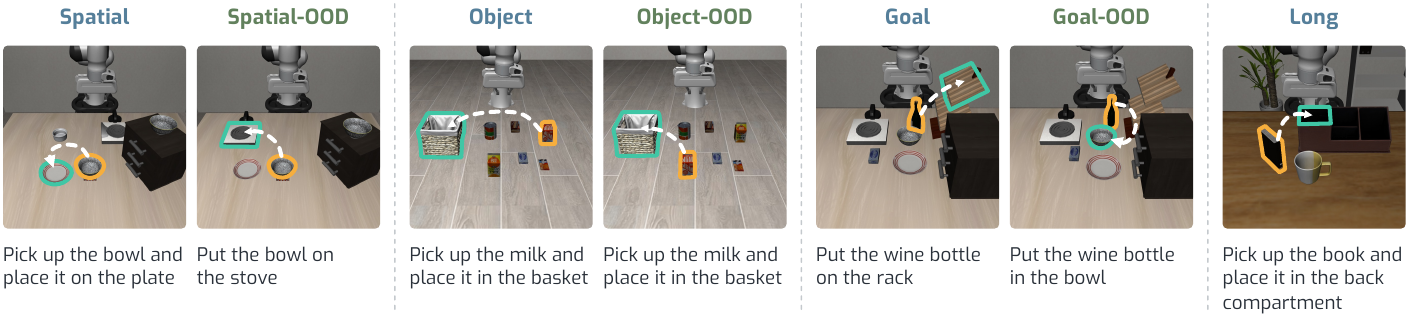}
    \caption{\textbf{Representative LIBERO and LIBERO-OOD tasks.}
    We show example scenes and abbreviated task instructions for the four
    LIBERO suites and three LIBERO-OOD suites. Colored contours mark the
    manipulated objects and target regions, and white dashed arrows indicate
    the intended object motions.}
    \label{fig:libero-task-examples}
    \vspace{-3pt}
\end{figure*}

\subsection{LIBERO Simulation}
\label{sec:appendix-libero-simulation}
Our evaluation covers four in-distribution (ID) suites
(\texttt{libero-\allowbreak spatial}, \texttt{libero-\allowbreak object}, \texttt{libero-\allowbreak goal},
and \texttt{libero-\allowbreak long}) and three out-of-distribution (OOD) suites
(\texttt{libero-\allowbreak spatial-\allowbreak ood}, \texttt{libero-\allowbreak object-\allowbreak ood}, and
\texttt{libero-\allowbreak goal-\allowbreak ood}), each containing $10$ tasks.
The OOD evaluation builds on LIBERO-OOD~\cite{LIBERO-OOD} and covers three dimensions of generalization:
\texttt{libero-\allowbreak spatial-\allowbreak ood} evaluates novel object-spatial configurations,
\texttt{libero-\allowbreak object-\allowbreak ood} assesses object identity grounding through
altered object bindings, and \texttt{libero-\allowbreak goal-\allowbreak ood} evaluates unseen
object--destination combinations.

For each task, we conduct $50$ evaluation episodes using environment reset
seeds disjoint from those used for video dreaming to test robustness to
randomized initial scene configurations.
Policies are conditioned on the original task instructions and executed
at $20$ Hz. The maximum episode lengths are $220$, $280$, $300$, and
$520$ steps for the four ID suites, and $310$, $290$, and $310$ steps
for the three OOD suites, respectively, following the suite order listed
above. Episodes terminate when the native success criterion is
satisfied.
We report the average success rate for each suite.
Representative scenes and task instructions are shown in
Figure~\ref{fig:libero-task-examples}.

\subsection{Expert-Policy Rollout Videos}
\label{sec:appendix-expert-policy-videos}
To disentangle the benefits of video supervision from generated video
quality, we collect successful policy rollouts as a source of high-quality
visual supervision. These rollouts serve as a reference for the potential
of video-only self-improvement as generated video quality improves.
Specifically, we collect rollouts from an ensemble of Mimic-Video~\cite{Mimic-video}
policies obtained at different stages of LoRA finetuning on
LIBERO training data. Despite achieving only $70$--$80\%$ success on seen
tasks, these policies exhibit complementary capabilities, allowing us to
collect successful trajectories across diverse OOD tasks.

For each selected task, we obtain $20$ successful rollouts from up to
$300$ attempts, retaining only trajectories that satisfy the native LIBERO
success criterion. Environment reset seeds are disjoint from those used
for policy evaluation. While both videos and actions are recorded,
action labels are used exclusively to examine the effect of additional
action supervision in Section~\textcolor{cvprblue}{\ref*{sec:action-supervision}}. For the video-quality ablation in Section~\textcolor{cvprblue}{\ref*{sec:analytic-results}} and the
architectural analyses in Section~\textcolor{cvprblue}{\ref*{sec:generality-video-only-adaptation}}, we provide the same externally
collected rollout videos as visual supervision across all evaluated models,
including Cosmos3-Nano, OpenWAM-$\alpha$, and the Fast-WAM variants, to ensure
a fair comparison. In the video-quality ablation, we replace the filtered
dreamed videos with successful rollout videos for the same tasks, matching
the number of filtered videos per task up to a maximum of $20$ rollout videos.

For the video scaling analysis in Section~\textcolor{cvprblue}{\ref*{sec:scaling-video-only-supervision}},
we progressively increase the number of supervised OOD
tasks to $N_v\in\{3,9,15,21\}$, with each larger subset
retaining all previously selected tasks and maintaining
equal coverage across \texttt{libero-\allowbreak spatial-\allowbreak ood},
\texttt{libero-\allowbreak object-\allowbreak ood}, and
\texttt{libero-\allowbreak goal-\allowbreak ood}.
Table~\ref{tab:ood-rollout-task-selection} details the task selection for each setting. For the one-shot analysis in Section~\textcolor{cvprblue}{\ref*{sec:one-shot-video-finetuning}},
we use only $1$ successful rollout video per task.
\begin{table}[t]
    \centering
    \caption{\textbf{OOD task selection for video supervision scaling.}
    Task indices start from $0$ within each OOD suite.
    Each selected task contributes $20$ successful rollout videos.}
    \label{tab:ood-rollout-task-selection}
    \begingroup
    \fontsize{8.5}{9}\selectfont
    \setlength{\aboverulesep}{1.5pt}
    \setlength{\belowrulesep}{1.5pt}
    \setlength{\tabcolsep}{1pt}
    \renewcommand{\arraystretch}{1.2}
    \begin{tabular*}{\columnwidth}{@{\extracolsep{\fill}}clllr@{}}
        \toprule
        $N_v$ & \textbf{Spatial-OOD} & \textbf{Object-OOD} & \textbf{Goal-OOD} & \textbf{Total} \\
        \midrule
        $3$ & $4$ & $2$ & $7$ & $60$ \\
        $9$ & $2,4,5$ & $0,1,2$ & $3,6,7$ & $180$ \\
        $15$ & $0,2,4,5,9$ & $0,1,2,6,9$ & $0,1,3,6,7$ & $300$ \\
        $21$ & $0,1,2,4,5,8,9$ & $0,1,2,3,6,8,9$ & $0,1,2,3,4,6,7$ & $420$ \\
        \bottomrule
    \end{tabular*}
    \endgroup
    \vspace{0pt}
\end{table}

\subsection{Real-World Franka}
\label{sec:appendix-real-world-franka}

\subsubsection{Hardware Setup}
\label{sec:appendix-hardware-setup}
Figure~\ref{fig:franka-hardware} illustrates our real-world manipulation setup.
We take the standard DROID~\cite{Droid} setup, with a Franka Research 3 (FR3) robot equipped with a Robotiq parallel-jaw
gripper, operating over a tabletop workspace. Two external cameras observe the workspace, while a wrist-mounted
camera provides close-range observations of object interactions.
The workspace contains everyday objects and receptacles, including bowls,
plates, mugs, and baskets, supporting tasks with different objects and goals.

\subsubsection{Evaluation Tasks and Protocol}
\label{sec:appendix-evaluation-protocol}
Figure~\ref{fig:franka-evaluation-tasks} shows the $5$ seen and $11$ unseen tasks
with their instructions and representative scenes.

\clearpage
\begin{table*}[!t]
    \centering
    \caption{\textbf{Additional finetuning baselines versus \ours on LIBERO.}
    All methods use Cosmos3-Nano. ID-Only Continued Finetuning continues training the base
    checkpoint on the original ID demonstrations without dreamed videos.
    We report success rates (\%); bold indicates the best result per column.
    Subscripts indicate absolute Avg.~OOD gains over Cosmos3-Nano in percentage points.}
    \label{tab:id-only-continued-finetuning}
    \begingroup
    \fontsize{8.842}{10.61}\selectfont
    \definecolor{idonlybaseline}{HTML}{FCE8E6}
    \definecolor{idonlyavg}{HTML}{EDF1F4}
    \definecolor{idonlyintersection}{HTML}{F1D0CD}
    \definecolor{idonlygain}{HTML}{B84412}
    \newcommand{\idonlydelta}[3][black]{#2\rlap{\ensuremath{_{\text{\textcolor{#1}{#3}}}}}}
    \setlength{\tabcolsep}{3pt}
    \renewcommand{\arraystretch}{1.03}
    \begin{tabular}{@{}l*{4}{c}>{\columncolor{idonlyavg}}c*{3}{c}>{\columncolor{idonlyavg}}c@{\hspace{1.8em}}}
        \toprule
        \multirow{2}{*}{\textbf{Method}}
        & \multicolumn{5}{c}{\textbf{In-Distribution}}
        & \multicolumn{4}{c}{\textbf{Out-of-Distribution}} \\
        \cmidrule(lr){2-6} \cmidrule(lr){7-10}
        & \textbf{Spatial} & \textbf{Object} & \textbf{Goal} & \textbf{Long}
        & \textbf{Avg. ID} & \textbf{Spatial} & \textbf{Object} & \textbf{Goal}
        & \textbf{Avg. OOD} \\
        \midrule
        \textbf{Cosmos3-Nano} & 96.4 & 98.6 & 93.4 & 90.4 & 94.7 & 7.2 & 0.0 & 7.8 & 5.0 \\
        \rowcolor{idonlybaseline}
        + ID-Only Continued Finetuning & 96.8 & 96.0 & \textbf{95.6} & \textbf{92.6} & \cellcolor{idonlyintersection}95.3 & 6.6 & 0.0 & 14.0 & \cellcolor{idonlyintersection}\idonlydelta{6.9}{+1.9} \\
        \rowcolor{idonlybaseline}
        + Language Augmentation Finetuning & \textbf{97.0} & 98.6 & 95.4 & 88.4 & \cellcolor{idonlyintersection}94.9 & 9.4 & 0.0 & 11.6 & \cellcolor{idonlyintersection}\idonlydelta{7.0}{+2.0} \\
        + \ours Iteration 1 & 96.6 & 98.8 & 94.4 & \textbf{92.6} & \textbf{95.6} & 34.4 & 1.4 & 39.6 & \idonlydelta{25.1}{+20.1} \\
        + \ours Iteration 2 & 93.6 & \textbf{99.0} & 94.6 & 90.8 & 94.5 & \textbf{38.4} & \textbf{10.4} & \textbf{66.0} & \idonlydelta[idonlygain]{\textbf{38.3}}{+33.3} \\
        \bottomrule
    \end{tabular}
    \endgroup
\end{table*}

\setlength{\stripsep}{5pt}
\begin{strip}
    \noindent\begin{minipage}{\textwidth}
    \captionsetup{type=table}
    \centering
    \caption{\textbf{Generalization categories of unseen real-world tasks.}
    $\checkmark$ indicates novel target objects (Object), unseen task goals (Goal),
    new manipulation primitives (Primitive), or novel combinations of previously
    seen objects, goals, and primitives (Composition).}
    \label{tab:franka-unseen-task-classification}
    \begingroup
    \small
    \setlength{\tabcolsep}{2pt}
    \renewcommand{\arraystretch}{1.2}
    \begin{tabular*}{0.90\textwidth}{@{\extracolsep{\fill}}rp{0.54\textwidth}cccc@{}}
        \toprule
        \textbf{\#} & \textbf{Task instruction} & \textbf{Object} & \textbf{Goal} & \textbf{Primitive} & \textbf{Composition} \\
        \midrule
        $1$ & Put the lemon on the white plate. & $\checkmark$ &  &  &  \\
        $2$ & Move the green grapes from the blue bowl into the black tray. & $\checkmark$ & $\checkmark$ &  &  \\
        $3$ & Move the green grapes from the white plate into the green bowl. & $\checkmark$ &  &  &  \\
        $4$ & Move the purple grapes from the white plate into the metal pan. &  & $\checkmark$ &  &  \\
        $5$ & Place the tape to the left of the robot base. &  & $\checkmark$ & $\checkmark$ &  \\
        $6$ & Put the bread into the green bowl. &  &  &  & $\checkmark$ \\
        $7$ & Put the bread into the metal pan. &  & $\checkmark$ &  &  \\
        $8$ & Put the towel on the plate. &  &  & $\checkmark$ &  \\
        $9$ & Put the green bottle into the green bowl. & $\checkmark$ &  &  &  \\
        $10$ & Put the orange on the white plate. & $\checkmark$ &  &  &  \\
        $11$ & Put the screwdriver on the white plate. & $\checkmark$ &  &  &  \\
        \bottomrule
    \end{tabular*}
    \endgroup
    \end{minipage}
    \par\vspace{6pt}
\end{strip}

\newsavebox{\frankahardwarelayoutbox}
\sbox{\frankahardwarelayoutbox}{%
    \begin{minipage}{\columnwidth}
    \par\smallskip\noindent\begin{minipage}{\columnwidth}
    \captionsetup{type=figure}
    \centering
    \captionsetup{skip=3pt}
    \includegraphics[width=\columnwidth]{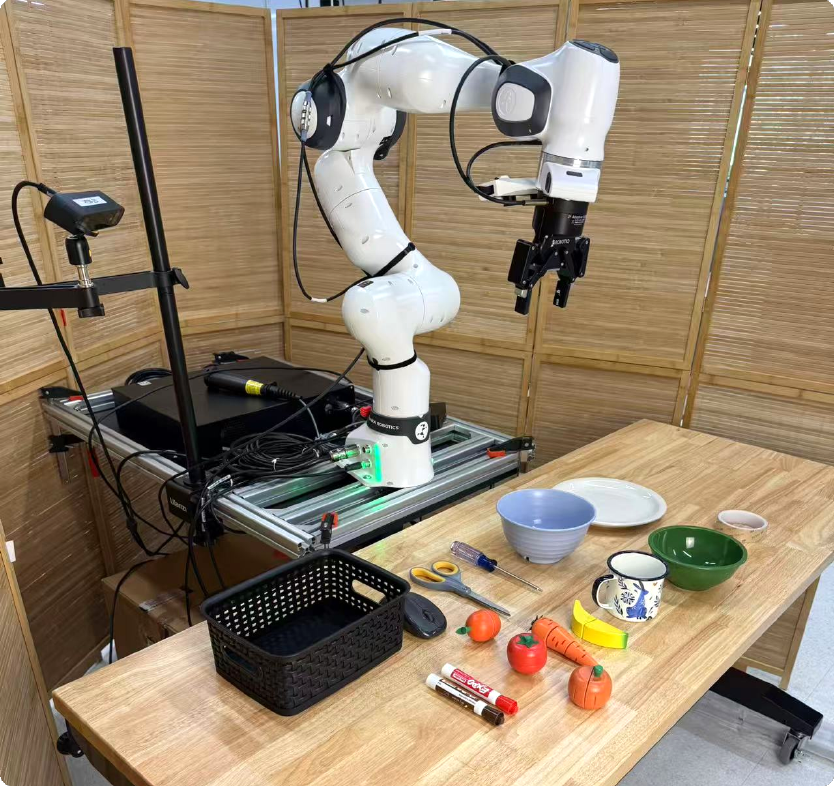}
    \caption{\textbf{Real-world DROID hardware setup.} A Franka arm with a parallel-jaw gripper operates over a tabletop workspace containing diverse objects and receptacles.}
    \label{fig:franka-hardware}
\end{minipage}\par\smallskip

    \end{minipage}%
}

\begin{figure*}[!t]
    \vspace{15pt}
    \centering
    \includegraphics[width=\textwidth]{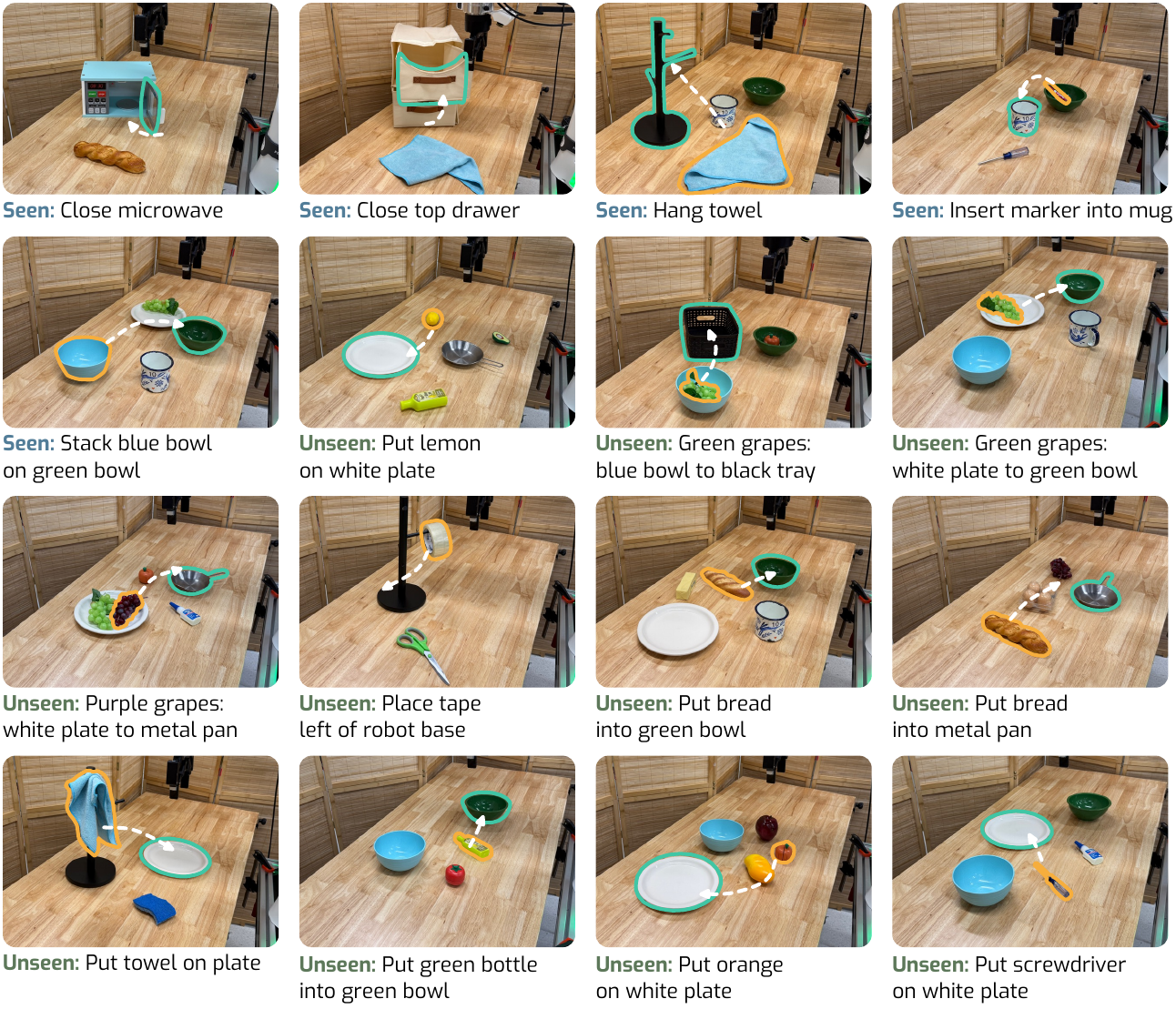}
    \caption{\textbf{Real-world Franka evaluation tasks.} Representative scenes and instructions for all $5$ seen and $11$ unseen tasks.}
    \label{fig:franka-evaluation-tasks}
\end{figure*}
\noindent\usebox{\frankahardwarelayoutbox}

The seen tasks are a subset of the $10$ tasks covered by our in-house training demonstrations.
The unseen tasks assess four dimensions of generalization: novel target
objects, unseen task goals, new manipulation primitives, and novel
combinations of previously seen objects, goals and manipulation primitives.
Table~\ref{tab:franka-unseen-task-classification} presents
the classification of unseen tasks across different
generalization categories, which are not mutually exclusive.

We evaluate each task over $10$ trials and report the average task success rate. We set 600 as the maximum policy rollout steps. A rollout is considered successful only if the robot manipulates the correct target objects and achieves the instructed goal.

\par\medskip
\noindent\begin{minipage}{\columnwidth}
    \captionsetup{type=figure}
    \centering
    \vspace{2.333pt}
    \includegraphics[width=0.95\columnwidth]{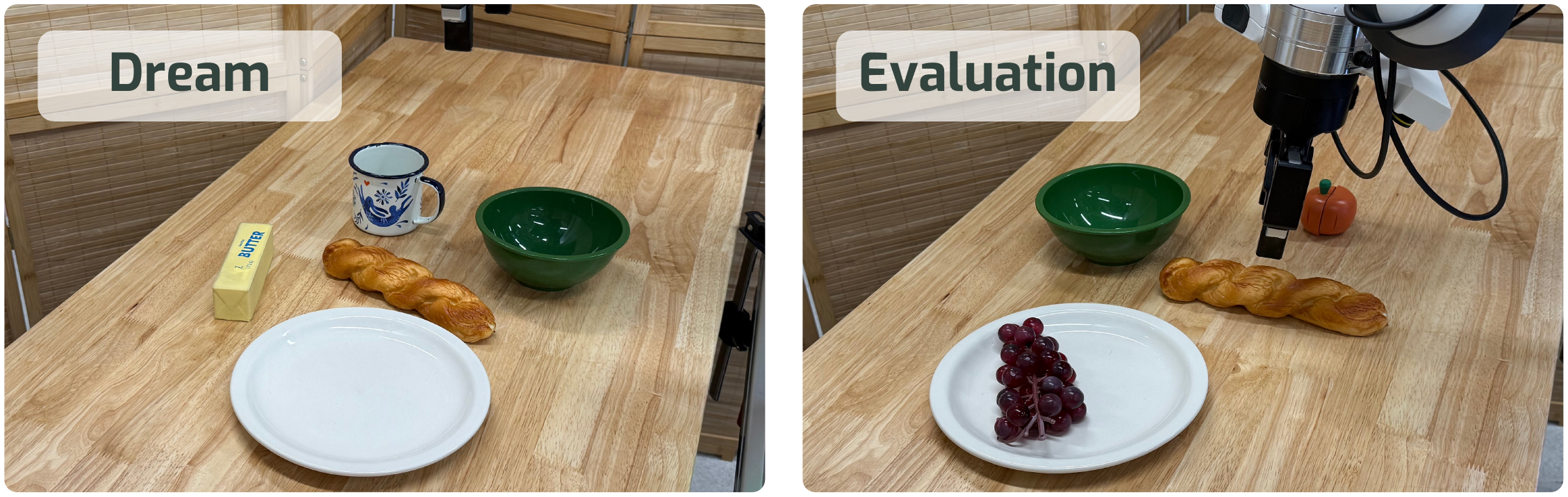}
    \caption{\ours performs well even when evaluation scenes differ from those used for video dreaming.}
    \label{fig:dream-vs-evaluation}
\end{minipage}
\par\medskip

\subsubsection{Dreaming and Evaluation Scenes}
\label{sec:appendix-evaluation-scenes}

For each real-world task, we generate dreamed videos from a single initial
scene. During policy evaluation, we introduce variations in
object placements, spatial relations, and distractor
objects and receptacles, while preserving the original
task objective. These variations introduce scene
configurations distinct from those used for video dreaming,
as illustrated in Figure~\ref{fig:dream-vs-evaluation}.

\subsection{Computational Budget}
\label{sec:appendix-computational-budget}
All training experiments are conducted on $4$ NVIDIA B200 $180$~GB GPUs.
We use $8$ NVIDIA L40 $48$~GB GPUs for simulation evaluation and
NVIDIA RTX PRO 6000 Blackwell $96$~GB GPUs for real-world Franka evaluation.

\section{Additional Experimental Results}
\label{sec:appendix-additional-experiments}

\subsection{ID-Only Continued Finetuning}
\label{sec:appendix-id-only}
To isolate the effect of dreamed video supervision from
additional training, we continue finetuning the same
Cosmos3-Nano baseline trained for $5$K steps on LIBERO
for another $1$K steps with a global batch size of $2048$.
We follow the same optimization settings as \ours
Iteration~1, including the optimizer and learning-rate
schedule (Appendix~\ref{sec:appendix-implementation-details}).

\setcounter{dbltopnumber}{2}
\setlength{\dbltextfloatsep}{8pt plus 1pt minus 2pt}
\makeatletter
\setlength{\@dblfptop}{0pt}
\setlength{\@dblfpsep}{12pt}
\setlength{\@dblfpbot}{0pt plus 1fil}
\makeatother
\begin{table*}[!t]
    \centering
    \captionsetup{skip=5pt}
    \caption{\textbf{Finetuning strategies for self-improvement.}
    Both strategies use Cosmos3-Nano and the same dreamed videos
    from Iteration~2. Joint \ours trains from the original
    pretrained checkpoint, whereas Continued \ours initializes from the baseline
    trained on seen tasks.
    We report per-suite success rates (\%) on LIBERO and LIBERO-OOD,
    with the best result in each column in bold.
    Subscripts denote absolute average OOD improvements over the baseline.}
    \label{tab:self-improvement-training-settings}
    \begingroup
    \fontsize{8.842}{10.61}\selectfont
    \definecolor{trainsettingavg}{HTML}{EDF1F4}
    \definecolor{trainsettinggain}{HTML}{B84412}
    \setlength{\tabcolsep}{3pt}
    \renewcommand{\arraystretch}{1.03}
    \newcommand{\trainsettingdelta}[2]{#1\rlap{\ensuremath{_{\text{\textcolor{trainsettinggain}{#2}}}}}}
    \begin{tabular}{@{}l*{4}{c}>{\columncolor{trainsettingavg}}c*{3}{c}>{\columncolor{trainsettingavg}}c@{\hspace{1.8em}}}
        \toprule
        \multirow{2}{*}{\textbf{Method}}
        & \multicolumn{5}{c}{\textbf{In-Distribution}}
        & \multicolumn{4}{c}{\textbf{Out-of-Distribution}} \\
        \cmidrule(lr){2-6} \cmidrule(lr){7-10}
        & \textbf{Spatial} & \textbf{Object} & \textbf{Goal} & \textbf{Long}
        & \textbf{Avg. ID} & \textbf{Spatial} & \textbf{Object} & \textbf{Goal}
        & \textbf{Avg. OOD} \\
        \midrule
        \textbf{Cosmos3-Nano} & 96.4 & 98.6 & 93.4 & 90.4 & 94.7 & 7.2 & 0.0 & 7.8 & 5.0 \\
        + Joint \ours & \textbf{98.4} & \textbf{99.2} & 93.4 & \textbf{95.8} & \textbf{96.7} & \textbf{40.4} & \textbf{14.6} & 62.6 & \trainsettingdelta{\textbf{39.2}}{+34.2} \\
        + Continued \ours & 93.6 & 99.0 & \textbf{94.6} & 90.8 & 94.5 & 38.4 & 10.4 & \textbf{66.0} & \trainsettingdelta{38.3}{+33.3} \\
        \bottomrule
    \end{tabular}
    \endgroup
\end{table*}

\begin{table*}[!t]
    \centering
    \captionsetup{skip=5pt}
    \caption{\textbf{Comparison of video-only and video--action dreaming.}
    We compare \ours Iteration~1 with an additional variant using dreamed video--action pairs on Cosmos3-Nano.
    We report per-suite success rates (\%) on LIBERO and LIBERO-OOD,
    with the best result in each column in bold.
    Subscripts denote absolute average OOD improvements over Cosmos3-Nano.}
    \label{tab:dreamed-video-actions}
    \begingroup
    \fontsize{8.842}{10.61}\selectfont
    \definecolor{dreamedactionbaseline}{HTML}{FCE8E6}
    \definecolor{dreamedactionintersection}{HTML}{F1D0CD}
    \definecolor{dreamedactionavg}{HTML}{EDF1F4}
    \definecolor{dreamedactiongain}{HTML}{B84412}
    \setlength{\tabcolsep}{3pt}
    \renewcommand{\arraystretch}{1.03}
    \newcommand{\dreamedactiondelta}[3][dreamedactiongain]{#2\rlap{\ensuremath{_{\text{\textcolor{#1}{#3}}}}}}
    \begin{tabular}{@{}l*{4}{c}>{\columncolor{dreamedactionavg}}c*{3}{c}>{\columncolor{dreamedactionavg}}c@{\hspace{1.8em}}}
        \toprule
        \multirow{2}{*}{\textbf{Method}}
        & \multicolumn{5}{c}{\textbf{In-Distribution}}
        & \multicolumn{4}{c}{\textbf{Out-of-Distribution}} \\
        \cmidrule(lr){2-6} \cmidrule(lr){7-10}
        & \textbf{Spatial} & \textbf{Object} & \textbf{Goal} & \textbf{Long}
        & \textbf{Avg. ID} & \textbf{Spatial} & \textbf{Object} & \textbf{Goal}
        & \textbf{Avg. OOD} \\
        \midrule
        \textbf{Cosmos3-Nano} & 96.4 & 98.6 & 93.4 & 90.4 & 94.7 & 7.2 & 0.0 & 7.8 & 5.0 \\
        \rowcolor{dreamedactionbaseline}
        + Dreamed Video-Actions & 96.4 & \textbf{99.0} & 94.0 & 92.2 & \cellcolor{dreamedactionintersection}95.4 & 27.2 & \textbf{9.2} & 13.8 & \cellcolor{dreamedactionintersection}\dreamedactiondelta[black]{16.7}{+11.7} \\
        + \ours Iteration 1 & \textbf{96.6} & 98.8 & \textbf{94.4} & \textbf{92.6} & \textbf{95.6} & \textbf{34.4} & 1.4 & \textbf{39.6} & \dreamedactiondelta{\textbf{25.1}}{+20.1} \\
        \bottomrule
    \end{tabular}
    \endgroup
\end{table*}

\newpage
\null\vfill\newpage
\null\vfill\newpage

\noindent The entire batch is
sampled from the original expert demonstrations in $\mathcal{D}_0$, with
joint video--action losses and no dreamed videos. Both methods use the original task instructions during
policy evaluation.

As shown in Table~\ref{tab:id-only-continued-finetuning},
ID-only continued finetuning yields only a marginal
improvement in average OOD success rate from $5.0\%$ to
$6.9\%$, while maintaining comparable ID performance.
In contrast, \ours Iteration~1 achieves an average OOD
success rate of $25.1\%$ under the same finetuning budget.
These results demonstrate that the substantial generalization
gains cannot be attributed solely to additional training
on the original expert demonstrations.

\subsection{Language Augmentation Finetuning}
\label{sec:appendix-language-augmentation-training}
To assess whether language augmentation alone improves generalization,
we train Cosmos3-Nano from the original pretrained model for $5$K steps
on the original expert demonstrations in $\mathcal{D}_0$. We generate detailed task descriptions using Cosmos3-Nano
following the procedure in
Appendix~\ref{sec:appendix-instruction-augmentation}.
During training, we follow the language sampling distribution
in Table~\ref{tab:video-generator-adaptation}, selecting the
original instruction with $50\%$ probability and each of
the $K=2$ augmented descriptions with $25\%$ probability.

\looseness=-1
Table~\ref{tab:id-only-continued-finetuning} shows that
language augmentation achieves $7.0\%$ average OOD success,
compared with $5.0\%$ for the baseline and $25.1\%$
for \ours Iteration~1. Thus, enriching the
language conditions provides only
limited gains, highlighting the benefit of dreamed video supervision
beyond language augmentation alone.

\subsection{Does the Finetuning Strategy Matter?}
\label{sec:appendix-training-settings}
We compare two training strategies for video-only self-improvement of
Cosmos3-Nano: (1) \textit{Joint \ours} starts from the original pretrained model and
jointly trains on expert demonstrations in $\mathcal{D}_0$ and filtered
dreamed videos in $\mathcal{D}_2^v$ for $5$K steps.
(2) \textit{Continued \ours}, the default configuration used in this paper,
starts from the LIBERO baseline trained for $5$K steps and finetunes for
an additional $1$K steps.
Both strategies use the same filtered dreamed videos from Iteration~2. Apart from initialization, all
settings are identical, including a global batch size of $2048$, a
$5{:}1$ expert-to-dreamed sampling ratio, and the training configuration
in Appendix~\ref{sec:appendix-implementation-details}. Dreamed videos
provide video-only supervision, while action supervision comes exclusively
from $\mathcal{D}_0$.

As shown in Table~\ref{tab:self-improvement-training-settings},
both Joint \ours and Continued \ours substantially improve
generalization, achieving $39.2\%$ and $38.3\%$ average OOD
success on LIBERO, compared with $5.0\%$ for the baseline.
While our primary setting considers policies already trained
on seen tasks and aims to extend their capabilities, these results
suggest that \ours is also effective when incorporated into
training from the original pretrained model.
Notably, Joint \ours requires no additional training steps
beyond the baseline training budget, while achieving
higher average ID ($96.7\%$ vs.~$94.7\%$) and OOD
($39.2\%$ vs.~$5.0\%$) success rates.
This may reflect better alignment between video generation
and action prediction through joint training.

\subsection{Do Dreamed Actions Help?}
\label{sec:appendix-more-experiments}
Prior self-improvement methods such as EVO-WAM~\cite{EVO-WAM} learn from
verified, self-generated video--action trajectories. Motivated by this
approach, we investigate whether adding verified dreamed actions provides
further benefits over the video-only supervision used by \ours.
Following its video--action verification approach, we prepare two auxiliary
models on $\mathcal{D}_0$: (1) \textit{a Cosmos3-Nano policy adapted with LoRA}
for $5$K steps with a global batch size of $2048$, using the same augmented
language conditions as \ours; and
(2) \textit{a Cosmos3-Nano-based IDM}, trained for $5$K steps with the same
batch size to predict actions from videos and language.

The adapted policy generates video--action trajectories
through open-loop rollouts. We first filter generated videos
using the same self-rewarding procedure as \ours, and then
verify action consistency using the IDM.
Specifically, we compute reconstruction MSE on per-dimension normalized
actions, averaged over all timesteps and action dimensions,
including the gripper. We retain video--action pairs below the $90$th
percentile of calibration errors ($0.025$), forming the
verified dataset $\mathcal{D}_1^{va}$.
Subsequent finetuning follows the same recipe as \ours
Iteration~1, with the sole difference being an additional
action prediction loss on dreamed trajectories.

As shown in Table~\ref{tab:dreamed-video-actions},
dreamed video--action supervision improves average OOD
success from $5.0\%$ to $16.7\%$, but remains substantially
below the $25.1\%$ achieved by video-only \ours, despite requiring
two additional training stages. Through analysis of the model-generated trajectories,
we identify two possible explanations for this
performance gap: \textit{(1) Video generalization.}
Joint video--action training and generation may compromise
video generalization compared with video-only dreaming.
\textit{(2) Action consistency.}
Generated trajectories often exhibit increasing IDM
reconstruction errors in later rollout chunks, where
actions become oscillatory, repetitive, or erratic
despite plausible early video predictions.

With the expert-rollout analysis in
Section~\textcolor{cvprblue}{\ref*{sec:action-supervision}}, these findings
suggest that additional dreamed action supervision
may not provide further generalization benefits over video-only supervision
when policies have already learned from video--action demonstrations
of the same robot embodiment and environment.
In this setting, \ours offers a simpler and more
effective approach to self-improvement through
video-only finetuning.

\section{Detailed Evaluation Results}
\label{sec:appendix-complete-results}

\subsection{Real-World Franka Results}
\label{sec:appendix-franka-complete-results}
Table~\ref{tab:franka-complete-results} presents the complete per-task success
rates for all $5$ seen and $11$ unseen Franka tasks, offering a more
fine-grained view of the results in Figure~\textcolor{cvprblue}{\ref*{fig:real-world-main}}. We report success rates over $10$ trials
per task and average success rates for the two task groups.
\begin{table*}[!t]
    \centering
    \caption{\textbf{Complete real-world Franka results.}
    We report success rates (\%) over $10$ trials per task.
    \ours is applied to Cosmos3-Nano. Bold indicates the best result per task,
    including ties.}
    \label{tab:franka-complete-results}
    \begingroup
    \small
    \definecolor{frankaoverall}{HTML}{FCE8E6}
    \definecolor{frankadreamone}{HTML}{FCE8E6}
    \definecolor{frankaintersection}{HTML}{F1D0CD}
    \setlength{\tabcolsep}{2pt}
    \renewcommand{\arraystretch}{1.10}
    \newcommand{\frankaresultstabular}{%
    \begin{tabular}{@{}l<{\hspace{2pt}}p{0.49\textwidth}cccc@{}}
        \toprule
        \textbf{\#} & \textbf{Task instruction} & $\boldsymbol{\pi_{0.5}}$ & \textbf{DreamZero} & \textbf{Cosmos3-Nano} & \textbf{\ours} \\
        \midrule
        \multicolumn{6}{c}{\textit{Seen tasks}} \\
        \cmidrule{1-6}
        $1$ & Stack the blue bowl on the green bowl. & \textbf{100.0} & 80.0 & 80.0 & 80.0 \\
        $2$ & Insert the marker into the mug. & 80.0 & 80.0 & 80.0 & \textbf{100.0} \\
        $3$ & Close the microwave. & 70.0 & 70.0 & 60.0 & \textbf{100.0} \\
        $4$ & Close the top drawer. & \textbf{90.0} & 70.0 & 80.0 & \textbf{90.0} \\
        $5$ & Hang the towel. & \textbf{60.0} & \textbf{60.0} & \textbf{60.0} & \textbf{60.0} \\
        \addlinespace[2pt]
        \rowcolor{frankaoverall}
        \multicolumn{2}{l}{\textbf{Avg. seen (\%)}} & 80.0 & 72.0 & 72.0 & \multicolumn{1}{>{\columncolor{frankaoverall}[\tabcolsep][0pt]}c@{}}{\textbf{86.0}} \\
        \midrule
        \multicolumn{6}{c}{\textit{Unseen tasks}} \\
        \cmidrule{1-6}
        $1$ & Put the lemon on the white plate. & 10.0 & 20.0 & 10.0 & \textbf{40.0} \\
        $2$ & Move the green grapes from the blue bowl into the black tray. & 40.0 & 30.0 & 20.0 & \textbf{60.0} \\
        $3$ & Move the green grapes from the white plate into the green bowl. & 50.0 & 60.0 & 50.0 & \textbf{90.0} \\
        $4$ & Move the purple grapes from the white plate into the metal pan. & 40.0 & 50.0 & 30.0 & \textbf{80.0} \\
        $5$ & Place the tape to the left of the robot base. & 20.0 & 10.0 & 10.0 & \textbf{50.0} \\
        $6$ & Put the bread into the green bowl. & 30.0 & 50.0 & 40.0 & \textbf{80.0} \\
        $7$ & Put the bread into the metal pan. & 20.0 & 40.0 & 30.0 & \textbf{90.0} \\
        $8$ & Put the towel on the plate. & 30.0 & 40.0 & 40.0 & \textbf{90.0} \\
        $9$ & Put the green bottle into the green bowl. & 20.0 & 20.0 & 10.0 & \textbf{30.0} \\
        $10$ & Put the orange on the white plate. & 50.0 & 50.0 & 60.0 & \textbf{90.0} \\
        $11$ & Put the screwdriver on the white plate. & 40.0 & 30.0 & 20.0 & \textbf{60.0} \\
        \addlinespace[2pt]
        \rowcolor{frankaoverall}
        \multicolumn{2}{l}{\textbf{Avg. unseen (\%)}} & 31.8 & 36.4 & 29.1 & \multicolumn{1}{>{\columncolor{frankaoverall}[\tabcolsep][0pt]}c@{}}{\textbf{69.1}} \\
        \bottomrule
    \end{tabular}%
    }
    \sbox0{\frankaresultstabular}
    \addtolength{\tabcolsep}{\dimexpr(0.96\textwidth-\wd0)/10\relax}
    \frankaresultstabular
    \endgroup
\end{table*}

\subsection{Video Scaling Behaviors}
\label{sec:appendix-video-scaling}
Table~\ref{tab:video-scaling-results} provides per-suite ID and OOD success
rates for Cosmos3-Nano with $N_v\in\{3,9,15,21\}$ video-supervised unseen
tasks, complementing the task-scaling analysis in
Section~\textcolor{cvprblue}{\ref*{sec:scaling-video-only-supervision}}.

\subsection{Video-Only Finetuning across Architectures}
\label{sec:appendix-generality-results}
For OpenWAM-$\alpha$ and the three Fast-WAM variants evaluated in
Section~\textcolor{cvprblue}{\ref*{sec:generality-video-only-adaptation}},
Table~\ref{tab:video-finetuning-generality-results} compares per-suite ID
and OOD success rates before and after video-only finetuning.
\par\smallskip
\noindent\begin{minipage}{\columnwidth}
    \captionsetup{type=table}
    \centering
    \caption{\textbf{Video-only supervision scaling with Cosmos3-Nano
    on LIBERO and LIBERO-OOD.}
    $N_v$ denotes the number of video-supervised unseen tasks.
    We report per-suite success rates (\%), with averages
    computed across the four ID and three OOD suites.}
    \label{tab:video-scaling-results}
    \begingroup
    \scriptsize
    \setlength{\tabcolsep}{1.6pt}
    \renewcommand{\arraystretch}{1.03}
    \resizebox{\columnwidth}{!}{%
    \begin{tabular}{@{}>{\columncolor{white}[0pt][\tabcolsep]}c*{8}{c}c@{\hspace{\tabcolsep}}}
        \toprule
        \multirow{2}{*}{$N_v$}
        & \multicolumn{5}{c}{\textbf{In-Distribution}}
        & \multicolumn{4}{c}{\textbf{Out-of-Distribution}} \\
        \cmidrule(lr){2-6} \cmidrule(lr){7-10}
        & \textbf{Spatial} & \textbf{Object} & \textbf{Goal} & \textbf{Long}
        & \textbf{Avg.} & \textbf{Spatial} & \textbf{Object} & \textbf{Goal}
        & \textbf{Avg.} \\
        \midrule
        3 & 97.0 & 97.6 & 93.2 & 89.8 & \textbf{94.4} & 15.0 & 8.6 & 15.6 & \cellcolor[HTML]{FDF9F0}\textbf{13.1} \\
        9 & 98.0 & 98.0 & 95.6 & 91.0 & \textbf{95.7} & 57.6 & 10.2 & 51.6 & \cellcolor[HTML]{FAEFDC}\textbf{39.8} \\
        15 & 95.4 & 98.6 & 95.0 & 91.8 & \textbf{95.2} & 63.2 & 36.6 & 74.4 & \cellcolor[HTML]{F6E3C5}\textbf{58.1} \\
        21 & 96.6 & 97.8 & 95.4 & 91.4 & \textbf{95.3} & 68.2 & 48.0 & 85.4 & \cellcolor[HTML]{F2D8AD}\textbf{67.2} \\
        \bottomrule
    \end{tabular}%
    }
    \endgroup
\end{minipage}
\par\smallskip

\begin{table*}[!t]
    \vspace{12pt}
    \centering
    \caption{\textbf{Video-only finetuning beyond unified models.}
    We report success rates (\%) before and after video-only finetuning with
    additional OOD videos from $21$ unseen tasks.
    Subscripts denote absolute average OOD improvements
    over the corresponding baselines. These results correspond to Fig.~\textcolor{cvprblue}{\ref*{fig:video-finetuning-generality}}.}
    \label{tab:video-finetuning-generality-results}
    \begingroup
    \fontsize{8.842}{10.61}\selectfont
    \setlength{\tabcolsep}{2.4pt}
    \renewcommand{\arraystretch}{1.03}
    \definecolor{generalitydarkgray}{HTML}{555B61}
    \definecolor{generalitygain}{HTML}{B84412}
    \definecolor{generalityavg}{HTML}{EDF1F4}
    \newcommand{\generalitydelta}[3][generalitygain]{\textbf{#2}\rlap{\ensuremath{_{\text{\textcolor{#1}{#3}}}}}}
    \begin{tabular*}{\textwidth}{@{\extracolsep{\fill}}l<{\hspace{0.6em}}ll*{4}{c}>{\columncolor{generalityavg}}c*{3}{c}>{\columncolor{generalityavg}}c@{\hspace{0.8em}}}
        \toprule
        \multicolumn{1}{c}{\multirow{2}{*}{\textbf{Model}}}
        & \multicolumn{1}{c}{\multirow{2}{*}{\textbf{Paradigm}}}
        & \multicolumn{1}{c}{\multirow{2}{*}{\textbf{Method}}}
        & \multicolumn{5}{c}{\textbf{ID}}
        & \multicolumn{4}{c}{\textbf{OOD}} \\
        \cmidrule(lr){4-8} \cmidrule(lr){9-12}
        & & & \textbf{Spatial} & \textbf{Object} & \textbf{Goal} & \textbf{Long}
        & \textbf{Avg. ID} & \textbf{Spatial} & \textbf{Object} & \textbf{Goal}
        & \textbf{Avg. OOD} \\
        \midrule
        \multirow{2}{*}{OpenWAM-$\alpha$} & \multirow{2}{*}{Joint} & Base & 99.0 & 99.6 & 98.8 & 98.6 & \textbf{99.0} & 17.4 & 0.0 & 49.8 & \textbf{22.4} \\
         &  & Video-Only Finetuning & 99.0 & 97.2 & 97.8 & 97.6 & \textbf{97.9} & 68.4 & 47.2 & 87.4 & \generalitydelta[generalitygain]{67.7}{+45.3} \\
        \midrule
        \multirow{2}{*}{Fast-WAM-Joint} & \multirow{2}{*}{Joint} & Base & 98.4 & 97.4 & 99.0 & 94.4 & \textbf{97.3} & 22.2 & 0.0 & 4.6 & \textbf{8.9} \\
         &  & Video-Only Finetuning & 98.6 & 98.2 & 97.0 & 95.0 & \textbf{97.2} & 71.8 & 51.4 & 86.0 & \generalitydelta[generalitygain]{69.7}{+60.8} \\
        \midrule
        \multirow{2}{*}{Fast-WAM-IDM} & \multirow{2}{*}{IDM} & Base & 99.2 & 98.2 & 98.2 & 94.8 & \textbf{97.6} & 9.2 & 0.0 & 7.8 & \textbf{5.7} \\
         &  & Video-Only Finetuning & 98.8 & 98.6 & 97.8 & 94.6 & \textbf{97.4} & 75.6 & 48.8 & 94.8 & \generalitydelta[generalitygain]{73.1}{+67.4} \\
        \midrule
        \multirow{2}{*}{Fast-WAM} & \multirow{2}{*}{Direct} & Base & 96.2 & 99.2 & 95.8 & 93.2 & \textbf{96.1} & 12.6 & 0.0 & 18.0 & \textbf{10.2} \\
         &  & Video-Only Finetuning & 97.0 & 99.6 & 97.8 & 92.2 & \textbf{96.6} & 27.0 & 0.0 & 38.2 & \generalitydelta[generalitydarkgray]{21.7}{+11.5} \\
        \bottomrule
    \end{tabular*}
    \endgroup
\end{table*}

\subsection{Self-Rewarding Analysis}
\label{sec:appendix-self-rewarding-analysis}
Beyond the filtering ablation in
Section~\textcolor{cvprblue}{\ref*{sec:analytic-results}}, we further examine
the effectiveness of self-rewarding across iterations of \ours.
For LIBERO-OOD, we sample $1500$ candidate dreamed videos across all
$30$ tasks in each iteration, with $50$ videos per task.
Under the same filtering criteria, the proportion of
accepted videos among these $1500$ candidates increases from $24.6\%$ in Iteration~1
to $34.8\%$ in Iteration~2, with an increase
in average OOD success rate from $25.1\%$ to $38.3\%$.
These results suggest that iterative dreaming produces
more useful visual supervision for self-improvement.

\section{Future Works and Limitations}
\label{sec:appendix-future-work-limitations}
\looseness=-1
\ours reveals several important challenges and promising
directions for future research. First, our experiments identify dreamed
video quality as a key bottleneck limiting the effectiveness of
self-improvement. Future work may prioritize physically grounded video
generation to produce more realistic object interactions and physically
consistent visual predictions. Another intriguing finding in our paper
is that improving video generation can also enhance action
generalization, even without additional action supervision.
Understanding how visual prediction translates into improved action
learning could reveal deeper connections between world modeling and
robotic control. More broadly, we hope \ours inspires more effective
strategies for bootstrapping unified world-action models over the long
term, and envision the potential of video-only training as a general
learning paradigm for foundation models beyond WAMs.

\clearpage
\makeatletter
\global\@colroom\@colht
\global\vsize\@colht
\makeatother
\phantomsection
\label{sec:appendix-references}
{\small
\renewcommand{\backrefxxx}[3]{\textcolor{cvprblue}{#1}}
\putbib[main]}
\makeatletter
\end{bibunit}
\makeatletter
\immediate\write\@auxout{\string\gdef\string\@extra@binfo{}}
\makeatother
\endgroup

\end{document}